%% file: main.tex
\documentclass{article}

\usepackage{microtype}
\usepackage{graphicx}
\usepackage{booktabs}
\usepackage{multirow}
\usepackage{hyperref}

\usepackage[preprint]{icml2027}

\usepackage{amsmath}
\usepackage{amssymb}
\usepackage{mathtools}
\usepackage{amsthm}
\usepackage{xcolor}
\usepackage[capitalize,noabbrev]{cleveref}

\theoremstyle{plain}
\newtheorem{theorem}{Theorem}[section]

\newtheorem{lemma}[theorem]{Lemma}
\newtheorem{corollary}[theorem]{Corollary}
\theoremstyle{definition}
\newtheorem{definition}[theorem]{Definition}
\theoremstyle{remark}

\newcommand{\R}{\mathbb{R}}
\newcommand{\E}{\mathbb{E}}
\newcommand{\tr}{\operatorname{tr}}
\newcommand{\rank}{\operatorname{rank}}
\newcommand{\Cov}{\operatorname{Cov}}
\newcommand{\KL}{\operatorname{KL}}
\newcommand{\Polar}{\operatorname{Polar}}

\icmltitlerunning{The Geometry of Forgetting Depends on the Optimizer}

\begin{document}

\twocolumn[
\icmltitle{The Geometry of Forgetting Depends on the Optimizer:\texorpdfstring{\\}{ }
Effective Interference Spectra in Multimodal LLM Post-Training}

\icmlsetsymbol{equal}{*}

\begin{icmlauthorlist}
\icmlauthor{Nolan Ho}{indep}
\icmlauthor{Menghan Zheng}{sysu}
\end{icmlauthorlist}

\icmlaffiliation{indep}{Independent Researcher}
\icmlaffiliation{sysu}{Sun Yat-sen University}
\icmlcorrespondingauthor{Nolan Ho}{kujyo.eia.serias@gmail.com}

\icmlkeywords{Multimodal Post-Training, Cross-Modal Forgetting, Optimizer Geometry, Muon, Spectral Trust Region, Fisher Information}
\vskip 0.3in
]

\printAffiliationsAndNotice{}

\begin{abstract}
Unified multimodal LLMs share backbone weights across vision, audio, and text while exhibiting separated modality gradient subspaces. Yet orthogonal projection onto calibrated subspaces frequently fails to prevent held-out forgetting, and switching optimizers shifts cross-modal KL divergence by orders of magnitude at matched displacement. We present a local diagnostic framework and empirical mechanism audit centered on the \textbf{Effective Interference Operator} $K_{X\to Y} = F_Y^{1/2} C_X F_Y^{1/2}$, coupling protected curvature $F_Y$ with the optimizer's update second moment $C_X = \E[dd^\top]$. Using two analytical tools---a fixed-rank optimal map with an exact four-term non-negative error decomposition, and a first-order identity ($\partial R_{\mathrm{diag}}/\partial q = 2\Cov_{p_q}(a_i,\log\sigma_i)$) for continuous spectral flattening from Momentum SGD ($q{=}1$) to exact Polar-SVD ($q{=}0$)---we audit four backbones (\textbf{LLaVA-1.5-7B}, \textbf{Qwen2.5-Omni-3B/7B}, \textbf{Qwen2.5-VL-7B}) in true FP32 with independent EMA-reset probes. Our audit reveals four concrete mechanisms: (i) rank-16 failure is driven $>99\%$ by subspace and mapping mismatch rather than rank truncation ($\le 0.23\%$), while singular-$C_X$ calibration yields training-identical maps ($<10^{-15}$) whose held-out risk flips from $+27.9\%$ to $-2.3\%$ (\emph{off-support non-identifiability}); (ii) on natural updates, our diagonal score ranks risk well ($0.833$ stratified AUROC, CI $[0.776,0.882]$) yet misses $29/35$ natural negatives via off-diagonal sign flips; (iii) practical 5-step \texttt{Muon-NS5} exceeds Polar-SVD KL by $4.2\times$--$9.7\times$ at matched energy; and (iv) in 3-seed 3B/7B bidirectional sweeps, update-space \texttt{Diag-Fisher} cuts $D_T^2$-normalized KL ($2.4\times$--$6.7\times$ vs.\ shuffled; $2.4\times$--$3.0\times$ vs.\ a layerwise rank-8 \texttt{Adam-NSCL} proxy on 3B EuroSAT, full-coordinate vs.\ rank-8) and improves discrete targets ($27/36$ vs.\ shuffled), whereas \texttt{Muon+SpecTR} lowers KL ($1.1\times$--$1.9\times$) without consistent discrete gains.
\end{abstract}

% =============================================================================
\section{Introduction}
\label{sec:intro}
% =============================================================================
Unified multimodal LLMs and vision-language models---such as Qwen2.5-Omni~\citep{xu2025qwen25omni}, Qwen2.5-VL~\citep{qwen2025vl}, and LLaVA-1.5~\citep{liu2024llava15}---process vision, audio, and text through shared transformer weights. Supervised post-training on one modality $X$ frequently degrades held-out modalities $Y$~\citep{colasurdo2026cmforget,wang2026caam}, motivating projection-based continual learning~\citep{farajtabar2020ogd,wang2021adamnscl,peng2025modgap,chavan2026sst} that removes updates along a calibrated protected subspace $U_Y$.

Empirical auditing exposes a sharper puzzle: despite separated modality gradient subspaces ($8.8\times$--$16.1\times$ higher within- than cross-modality overlap on task prompts; $2.4\times$--$7.2\times$ under matched content; Appendix~\ref{app:msr}), hard rank-$r$ orthogonal projection routinely underperforms or amplifies held-out quadratic risk, whereas switching optimizers (Momentum SGD, AdamW~\citep{loshchilov2019adamw}, Muon~\citep{jordan2024muon}) shifts local cross-modal KL by \textbf{one to four orders of magnitude at matched unit displacement}.

\begin{quote}
\emph{Why do finite-rank projections break down despite separated gradient subspaces, and how does the optimizer itself govern the local geometry of cross-modal forgetting?}
\end{quote}

We investigate this question through a local quadratic diagnostic framework: \textbf{cross-modal protectability is co-determined by held-out protected curvature $F_Y$ and the optimizer's uncentered update second moment $C_X = \E[dd^\top]$ via the \emph{Effective Interference Operator} $K_{X\to Y} = F_Y^{1/2} C_X F_Y^{1/2}$.}

\newpage
\paragraph{Contributions.}
\begin{enumerate}
\item \textbf{Fixed-Rank Analysis \& Exact 4-Term Error Decomposition (\Cref{sec:theory}).} Building on weighted low-rank approximation under a combined risk-plus-distortion metric $A = F_Y + \lambda H$, \Cref{thm:capacity} derives the regularized rank-$r$ optimum $B_r^*$ and decomposes any rank-$\le r$ map's objective into four exact non-negative terms: \emph{regularization floor}, \emph{rank tail}, \emph{subspace error}, and \emph{mapping mismatch}. Its $r\!\to\!P$ limit recovers smooth proximal Fisher shrinkage~\citep{kirkpatrick2017ewc,saha2023sgp}, while singular-$C_X$ calibration exposes off-support non-identifiability.
\item \textbf{Diagnostic Identity for Continuous Spectral Flattening (\Cref{sec:theory}).} For the continuous interpolation family $D_q \propto U\Sigma^q V^\top$ ($q\!\in\![0,1]$) from Momentum SGD ($q{=}1$) to exact Polar-SVD ($q{=}0$), \Cref{thm:muon-sign} proves $\partial R_{\mathrm{diag}}/\partial q = 2\Cov_{p_q}(a_i, \log\sigma_i)$, paired with a same-$K$ off-diagonal perturbation bound (\Cref{cor:cert}). Crucially, we distinguish this exact-Polar diagnostic from practical 5-step \texttt{Muon-NS5}.
\item \textbf{Cross-Family Mechanism Audit \& End-to-End Validation (\Cref{sec:audit,sec:e2e}).} Across \textbf{LLaVA-1.5-7B}, \textbf{Qwen2.5-Omni-3B/7B}, and \textbf{Qwen2.5-VL-7B} using independent EMA-reset probes in true FP32, we quantify natural-only ranking accuracy and off-diagonal failure modes, pinpoint why rank-16 protection fails and where practical \texttt{Muon-NS5} diverges from Polar-SVD, verify displacement-normalized KL gains in bidirectional supervised post-training sweeps (including 7B and longer-horizon checks), and demonstrate causal control of teacher-forced stopping margins via \textbf{EOS-only} calibration.
\end{enumerate}

\begin{figure*}[t]
\centering
\includegraphics[width=0.99\textwidth]{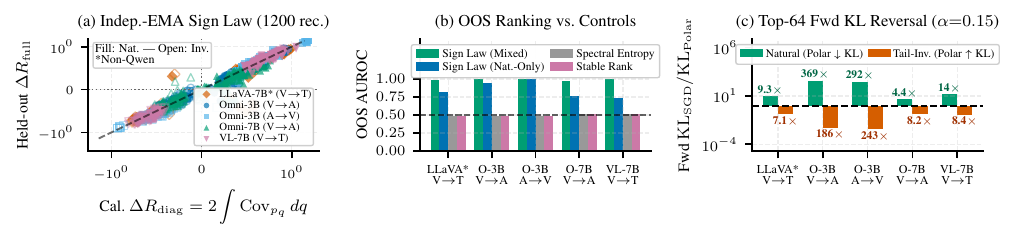}
\caption{\textbf{Out-of-sample spectral-flattening audit across four backbones (true FP32, independent EMA-reset probes).} \textbf{(a)} Calibration-predicted $\Delta R_{\mathrm{diag}}^{\mathrm{cal}}$ vs.\ held-out full risk change $\Delta R_{\mathrm{full}}$ on natural (filled) and tail-inverted (open) probes. \textbf{(b)} Out-of-sample AUROC against spectrum-only invariance controls (Entropy, Stable Rank $\approx 0.50$), showing strong natural-only ranking ($0.737$--$0.997$; pooled stratified $0.833$). \textbf{(c)} Controlled top-64 truncated forward-KL reversal sanity check ($\alpha{=}0.15$): exact Polar reduces KL $4.4\times$--$369\times$ naturally and amplifies KL $7.1\times$--$243\times$ when the SGD comparator's spectrum is inverted ($20/20$ pairs).}
\label{fig:muon-sign}
\end{figure*}

% =============================================================================
\section{Local Quadratic Setup and Effective Interference}
\label{sec:setup}
% =============================================================================
Let $\theta \in \R^P$ denote the shared transformer trunk of a multimodal LLM with target modality $X$ and protected modality $Y$. All theoretical statements below hold verbatim on any parameter subset $P_{\mathrm{sel}} \subseteq P$; in our mechanism audits (\Cref{sec:audit}), we evaluate selected 2D attention and MLP projections ($P_{\mathrm{sel}} \in [162\text{M}, 490\text{M}]$), whereas end-to-end sweeps (\Cref{sec:e2e}) update all 2D shared-trunk weights (or the full trunk for stopping-boundary interventions).

On $N_Y$ disjoint held-out $Y$ samples, local second-order token-averaged forward KL satisfies $2\KL_Y(\theta_0\|\theta_0 - d) = d^\top F_Y^{\mathrm{model}} d + O(\|d\|^3)$, governed by the \emph{model Fisher}~\citep{kunstner2019limitations}:
\[
F_Y^{\mathrm{model}} = \frac{1}{N_Y}\sum_{j=1}^{N_Y}\frac{1}{T_j}\sum_{t=1}^{T_j}\E_{\hat{y}_t\sim p_{\theta_0}}\!\bigl[g_{j,t}(\hat{y}_t)g_{j,t}(\hat{y}_t)^\top\bigr].
\]
Calibration typically estimates the \emph{empirical Fisher} $F_Y^{\mathrm{emp}} = \frac{1}{N_Y} G_Y^\top G_Y \in \mathbb{S}_+^P$ on ground-truth labels ($G_Y \in \R^{N_Y \times P}$); our analysis holds for any PSD $F_Y$, and \Cref{sec:audit} reconciles $F_Y^{\mathrm{emp}}$ against an unbiased Monte-Carlo model-Fisher estimator $\hat{F}_Y^{\mathrm{MC}}$ (with $K$-sweep variance audit in Appendix~\ref{app:ksweep}). Throughout, we separate local quadratic risk and teacher-forced KL from discrete free-decoding accuracy, WER, and stopping boundaries (\Cref{sec:e2e}).

\paragraph{Why relative subspace separation does not imply protectability.}
While the ratio of within- to cross-modality gradient subspace overlap reaches $8.8\times$--$16.1\times$ on task prompts ($2.4\times$--$7.2\times$ under matched content; Appendix~\ref{app:msr}), ratios are scale-invariant: low absolute split-to-split overlap ($0.0026$--$0.0952$ at $r{=}8$) means empirical rank-$r$ bases transfer weakly to held-out $Y$ data. Moreover, adaptive optimizers transform gradients $g_X$ into updates $d = \mathcal{O}(g_X)$ with uncentered second moment $C_X = \frac{1}{M_X} D_X^\top D_X \in \mathbb{S}_+^P$~\citep{chavan2026sst,chen2026overrefusal}.

\begin{definition}[Effective Interference Operator]
\label{def:effective-op}
Given protected curvature $F_Y \in \mathbb{S}_+^P$ and optimizer uncentered update second moment $C_X = \E[d d^\top] \in \mathbb{S}_+^P$ on an independent target distribution, the \emph{Effective Interference Operator} is
\begin{equation}
K_{X\to Y} := F_Y^{1/2} C_X F_Y^{1/2} \in \mathbb{S}_+^P.
\end{equation}
Its trace $\tr(K_{X\to Y}) = \tr(F_Y C_X) = \E[d^\top F_Y d]$ equals unprotected local quadratic risk, and its non-zero eigenvalues match the squared singular values of $M_{Y,X} = (N_Y M_X)^{-1/2} G_Y D_X^\top$. Forming the joint Gram matrix of $\{G_{\mathrm{cal}}, G_{\mathrm{held}}, D_{\mathrm{tr}}, D_{\mathrm{te}}\}$ via column-chunked FP64 accumulation ($\text{max err} \le 1.4\times 10^{-12}$) enables exact parameter-space operator algebra for $P_{\mathrm{sel}} > 4\times 10^8$.
\end{definition}

% =============================================================================
\section{Local Diagnostic Analysis}
\label{sec:theory}
% =============================================================================
Consider a fixed linear rank-$r$ update correction $d \mapsto (I - B)d$ ($\rank(B) \le r$) evaluated on an independent target update distribution with second moment $C_X = \E[dd^\top]$. To penalize the trivial zero-learning map $B=I$, we pair held-out protected risk $\mathcal{R}(B) := \E[((I-B)d)^\top F_Y ((I-B)d)]$ with an update-distortion penalty $\mathcal{D}(B) := \E[(Bd)^\top H (Bd)] = \tr(B^\top H B C_X)$ ($H \in \mathbb{S}_{++}^P$).

\begin{theorem}[Fixed-Rank Optimal Map, Exact 4-Term Decomposition, and Woodbury Limit]
\label{thm:capacity}
Let $F_Y, C_X \in \mathbb{S}_+^P$, $H \in \mathbb{S}_{++}^P$, $\lambda > 0$, and $1 \le r \le P$. Set $A := F_Y + \lambda H \succ 0$ and $Z := A^{-1/2} F_Y C_X^{1/2}$ with singular values $\sigma_1(Z) \ge \dots \ge \sigma_P(Z) \ge 0$ and best rank-$r$ approximation $Z_r$.
\begin{enumerate}
\item \textbf{Regularized Optimum \& Weak-Duality Bound.} Over all fixed maps $\rank(B) \le r$,
\begin{equation}
\min_{\mathrm{rk}(B)\le r}[\mathcal{R}(B)+\lambda\mathcal{D}(B)] = \tr(F_Y C_X) - \sum_{i\le r}\sigma_i^2(Z),
\end{equation}
attained by $B_r^* = A^{-1/2} Z_r C_X^{\dagger/2}$. By weak duality, any rank-$r$ map with $\mathcal{D}(B) \le \epsilon$ obeys $\mathcal{R}(B) \ge \sup_{\lambda > 0}[\tr(F_Y C_X) - \sum_{i\le r}\sigma_i^2(Z_\lambda) - \lambda\epsilon]$ (without asserting zero duality gap for arbitrary hard budgets), and first-order target distortion obeys $\E|\langle g_X, Bd\rangle| \le \sqrt{\E\|H^{-1/2}g_X\|_2^2\,\mathcal{D}(B)}$.
\item \textbf{Exact Four-Term Error Decomposition.} For any $\rank(B)\le r$, let $L := A^{1/2} B C_X^{1/2}$ and $P_V$ be the orthogonal projector onto $V := \operatorname{range}(A^{1/2} B)$. Then
\begin{align}
&\mathcal{R}(B)+\lambda\mathcal{D}(B) = \underbrace{\tr(F_Y C_X) - \|Z\|_F^2}_{\text{(Ia) Reg.\ Floor }\ge 0} \nonumber\\
&\quad + \underbrace{\sum_{i>r} \sigma_i^2(Z)}_{\text{(Ib) Rank Tail }\ge 0}
+ \underbrace{\sum_{i=1}^r \sigma_i^2(Z) - \|P_V Z\|_F^2}_{\text{(II) Subspace Err.\ }\ge 0} \nonumber\\
&\quad + \underbrace{\|L - P_V Z\|_F^2}_{\text{(III) Map Mismatch }\ge 0}.
\label{eq:four-term}
\end{align}
\item \textbf{Full-Rank Woodbury Limit ($r\!\to\!P$).} Removing the rank cutoff yields the unique $C_X$-independent map on $\operatorname{range}(C_X)$,
\begin{equation}
(I - B^*_\infty) d = (H + \gamma F_Y)^{-1} H d, \qquad \gamma := \lambda^{-1}.
\label{eq:woodbury}
\end{equation}
For $H=I$ and $F_{\mathrm{cal}} = U \operatorname{diag}(\mu) U^\top$, this reduces to smooth spectral shrinkage $d - U \operatorname{diag}(\frac{\gamma\mu_k}{1+\gamma\mu_k}) U^\top d$, recovering proximal Fisher shrinkage~\citep{kirkpatrick2017ewc,saha2023sgp}.
\end{enumerate}
\end{theorem}

Proof in Appendix~\ref{app:proofs} (via weighted Eckart--Young and Ky Fan variational identities). Two caveats govern empirical auditing: (a) non-negativity of Term~(II) requires $\rank(B)\le r$, so full-support Woodbury maps $B_{\mathrm{wb}} = (F_{\mathrm{cal}}+\lambda I)^{-1}F_{\mathrm{cal}}$ act on $r_{F_c} = \rank(F_{\mathrm{cal}}) \le n_{\mathrm{cal}}$, and isolating Rank Tail~(Ib) requires $\rank(C_X) > r$; (b) \Cref{thm:capacity} governs in-distribution quadratic risk, does \emph{not} imply a universal per-instance KL ordering among heuristic projectors, and leaves $B_r^*$ unconstrained on $\ker(C_{\mathrm{tr}})$ under singular $C_{\mathrm{tr}}$ (\Cref{sec:audit}). Online \Cref{alg:muon-spectr} implements layerwise shrinkage via streaming Brand thin SVD~\citep{brand2002incremental}.

\paragraph{Continuous spectral-flattening diagnostic identity.}
For any 2D weight matrix $W \in \R^{m\times n}$ with non-zero momentum $M = \sum_{i=1}^k \sigma_i u_i v_i^\top$ (compact SVD, modes $b_i := \operatorname{vec}(u_i v_i^\top)$), consider the Frobenius-normalized flattening family for $q\in[0,1]$:
\begin{align}
D_q &:= \frac{U \Sigma^q V^\top}{\|\Sigma^q\|_F} = \sum_{i=1}^{k} w_q(i)\, u_i v_i^\top, \nonumber\\
w_q(i) &:= \frac{\sigma_i^q}{\sqrt{\sum_{j=1}^k \sigma_j^{2q}}},
\end{align}
interpolating normalized Momentum SGD ($q{=}1$) to exact Polar-SVD ($q{=}0$). Let $(K_{\mathrm{mode}})_{ij} := b_i^\top F_Y^{(W)} b_j$, $a_i := (K_{\mathrm{mode}})_{ii} \ge 0$, and $E := K_{\mathrm{mode}} - \operatorname{diag}(a)$ denote off-diagonal mode coupling.

\begin{theorem}[Diagnostic Identity for Continuous Spectral Flattening]
\label{thm:muon-sign}
Let $p_q(i) := w_q(i)^2$ and $\mu_q := \sum_{j=1}^k p_q(j)\log\sigma_j$. Then $R_{\mathrm{full}}(q) := w_q^\top K_{\mathrm{mode}} w_q$ and $R_{\mathrm{diag}}(q) := \sum_{i=1}^k p_q(i) a_i$ satisfy:
\begin{align}
\frac{\partial R_{\mathrm{full}}(q)}{\partial q} &= 2\, w_q^\top K_{\mathrm{mode}}\bigl(\operatorname{diag}(\log\sigma) - \mu_q I\bigr) w_q, \\
\frac{\partial R_{\mathrm{diag}}(q)}{\partial q} &= 2\,\Cov_{p_q}\!\bigl(a_i, \log\sigma_i\bigr).
\label{eq:muon-cov}
\end{align}
Hence $\Delta R_{\mathrm{diag}} := R_{\mathrm{diag}}(1) - R_{\mathrm{diag}}(0) = 2\int_0^1 \Cov_{p_q}(a, \log\sigma)\,dq$: flattening ($q:1\!\to\!0$) lowers $R_{\mathrm{diag}}$ when sensitivity aligns with dominant singular modes ($\Cov > 0$) and raises it when aligned with tail modes ($\Cov < 0$).
\end{theorem}

\begin{corollary}[Same-$K$ Off-Diagonal Bound]
\label{cor:cert}
Decompose $K_{\mathrm{mode}} = \operatorname{diag}(a) + E$ ($E = E^\top$). For any fixed $(K_{\mathrm{mode}}, U, \Sigma, V)$,
\begin{equation}
\bigl|\Delta R_{\mathrm{full}} - \Delta R_{\mathrm{diag}}\bigr| \le 2\|E\|_{\mathrm{op}}\sqrt{1 - \langle w_1, w_0\rangle^2},
\label{eq:cert}
\end{equation}
where $\Delta R_{\mathrm{full}} := R_{\mathrm{full}}(1) - R_{\mathrm{full}}(0)$. Thus $|\Delta R_{\mathrm{diag}}| > 2\|E\|_{\mathrm{op}}\sqrt{1 - \langle w_1, w_0\rangle^2}$ guarantees $\operatorname{sign}(\Delta R_{\mathrm{full}}) = \operatorname{sign}(\Delta R_{\mathrm{diag}})$ for that same $K_{\mathrm{mode}}$.
\end{corollary}

Proofs (plus structured left-null-space preservation vs.\ non-commutation for polar/Newton--Schulz maps) appear in Appendix~\ref{app:proofs}. Two boundaries are essential: (1) \Cref{cor:cert} is strictly a \emph{same-$K$} identity---under calibration-to-held split shift $\delta K := K_{\mathrm{held}} - K_{\mathrm{cal}}$, an additional error $\le 2\|\delta K\|_{\mathrm{op}}\sqrt{1-\langle w_1,w_0\rangle^2}$ enters, so checking \eqref{eq:cert} on $K_{\mathrm{cal}}$ is a conservative selection heuristic rather than a cross-split guarantee; and (2) \Cref{thm:muon-sign} analyzes \emph{exact Polar-SVD} ($q{=}0$), not the 5-step Newton--Schulz approximation \texttt{Muon-NS5} used in practice (\Cref{sec:audit}).

\begin{algorithm}[t]
\caption{Layerwise Spectral Trust Region (\texttt{Muon+SpecTR})}
\label{alg:muon-spectr}
\begin{algorithmic}[1]
\STATE {\bfseries Input:} Frozen $\theta_0$, calibration set $\mathcal{D}_{\mathrm{cal}}^Y$ ($n$ items), damping $\gamma > 0$, rank cap $r_{\max}$, base optimizer $\mathcal{O}\in\{\text{Muon-NS5}, \text{AdamW}\}$.
\STATE {\bfseries Calibrate (streaming FP32):} Per layer $\ell$, accumulate per-sample gradients via Brand thin SVD into $(U_\ell, \mu_\ell)$ (orthogonality error $\le 2.78\!\times\!10^{-6}$).
\STATE {\bfseries Shrinkage weights:} Normalize $\tilde{\mu}_{\ell,k} \leftarrow \mu_{\ell,k} / \mu_{\ell,1}$; set $w_{\ell,k} \leftarrow \frac{\gamma \tilde{\mu}_{\ell,k}}{1 + \gamma \tilde{\mu}_{\ell,k}}$.
\FOR{post-training step $t = 1, \dots, T$}
  \STATE Compute target gradient $g_t$ on $B_t \sim p_X$; step $\mathcal{O}$ to candidate update $\Delta_t$.
  \STATE Shrink layerwise ($O(r_{\max} P)$): $\tilde{\Delta}_{t,\ell} \leftarrow \Delta_{t,\ell} - U_\ell \operatorname{diag}(w_\ell)(U_\ell^\top \Delta_{t,\ell})$; set $\theta_t \leftarrow \theta_{t-1} + \tilde{\Delta}_t$.
\ENDFOR
\end{algorithmic}
\end{algorithm}

% =============================================================================
\section{Cross-Family Mechanism Audits}
\label{sec:audit}
% =============================================================================
We audit \Cref{thm:capacity,thm:muon-sign,cor:cert} in \textbf{true FP32} at fixed $\theta_0$ across \textbf{four backbones spanning two LLM/VLM families}: \textbf{LLaVA-1.5-7B} (Vicuna/LLaMA-2-7B + CLIP ViT-L/14~\citep{liu2024llava15}, $\mathrm{V}\!\to\!\mathrm{T}$, $P_{\mathrm{sel}}=421.5$M, layers $\{2,16,30\}$), \textbf{Qwen2.5-Omni-3B} ($\mathrm{V}\!\leftrightarrow\!\mathrm{A}$, $P_{\mathrm{sel}}=162.0$M, $\{2,18,34\}$), \textbf{Qwen2.5-Omni-7B} ($\mathrm{V}\!\leftrightarrow\!\mathrm{A}$, $P_{\mathrm{sel}}=489.9$M, $\{2,14,26\}$), and \textbf{Qwen2.5-VL-7B} ($\mathrm{V}\!\to\!\mathrm{T}$), auditing the 15 selected 2D projections (\texttt{q/k/v/o/down}) across three depths. To eliminate optimizer-history leakage across splits, we \textbf{reset EMA states ($m{=}0, v{=}0$) before every sign-audit probe} and \textbf{between $D_{\mathrm{tr}}$ and $D_{\mathrm{te}}$} in operator audits.

\paragraph{Evaluated protection maps.}
Given calibration empirical Fisher $F_c = U_c \operatorname{diag}(\mu) U_c^\top$ (support rank $r_{F_c} = n_{\mathrm{cal}}$) and training update second moment $C_{\mathrm{tr}}$, we compare six AdamW update maps:
(1) \texttt{Fisher}$_{16}$: rank-16 hard projector onto top eigenvectors of $F_c$;
(2) \texttt{WB}$_{16}$: rank-16 truncated Woodbury shrinkage on $F_c$;
(3) \texttt{FCF}$_{16}$: rank-16 projector onto top eigenvectors of $F_c C_{\mathrm{tr}} F_c$ (ignoring square-root whitening);
(4) \texttt{True-$K_{16}$}: rank-16 projector onto top eigenvectors of the exact cross-operator $K_c = F_c^{1/2} C_{\mathrm{tr}} F_c^{1/2}$;
(5) \texttt{Hard}$_{\mathrm{full}}$: full-support hard projector $U_c U_c^\top$ ($r{=}r_{F_c}$); and
(6) \texttt{Woodbury}: full-support smooth shrinkage $(I + \gamma F_c)^{-1}\gamma F_c$.

\input{tables_v7_auto}

\paragraph{Finding 1: Natural-update ranking, off-diagonal flips, and controlled KL reversal (\Cref{fig:muon-sign}, \Cref{tab:signlaw-oos}).}
Across all 5 settings, we run $8$ independent 3-step momentum trajectories at $\theta_0$ ($m{=}0$ reset before each, $24$ disjoint batches) $\times 15$ matrices ($120$ natural updates per setting; $600$ total), paired with $120$ \emph{spectrum-matched tail-inverted} diagnostic controls $M_{\mathrm{inv}} = U_{:k}\operatorname{flip}(\Sigma_{:k})V_{:k}^\top$ ($k\le 64$). Predicting held-out $\Delta R_{\mathrm{full}}$ from disjoint $G_{\mathrm{cal}}$ ($n_{\mathrm{cal}}{=}64, n_{\mathrm{held}}{=}48$) yields:
(i) \textbf{Natural-only ranking with cluster-bootstrap CIs}: all 5 settings contain natural negatives ($35/600$ total). Pooling within-setting rankings without cross-setting scale confounding yields a \textbf{stratified natural-only AUROC of $0.833$ (trajectory-cluster 95\% CI $[0.776, 0.882]$; leave-one-setting-out $0.813$--$0.869$)}, with per-setting AUROC $0.737$--$0.997$, pooled natural Spearman $\rho{=}0.862$--$0.967$, and within-matrix median $\rho{=}0.405$--$0.786$ (separating trajectory ranking from matrix scale). Because settings with only $2$--$3$ natural negatives have wider per-setting uncertainty, the pooled stratified CI provides the primary summary. Spectrum-only invariance baselines (Entropy, Stable Rank) sit near $0.50$ on mixed sets (Appendix~\ref{app:precision}).
(ii) \textbf{Why zero-threshold classification fails (off-diagonal flips)}: \textbf{29/35 (82.9\%)} of natural negatives have $\Delta R_{\mathrm{diag}}^{\mathrm{held}} > 0$ overturned by off-diagonal cross-terms $E$ (median bounded cross share $0.48$--$0.58$). Consequently, zero-threshold classification ($\Delta R_{\mathrm{diag}}^{\mathrm{cal}} \le 0$) achieves only \textbf{14.3\% recall} ($5/35$, 95\% CI $2.9\%$--$28.1\%$; $\mathrm{FP}{=}1$, FPR $0.18\%$, precision $83.3\%$). Applying \eqref{eq:cert} on $K_{\mathrm{cal}}$ selects $69/1{,}200$ ($5.8\%$ coverage; $61$ natural positive, $8$ inverted negative, $0$ natural negative) at \textbf{69/69 held-out precision} (two-sided Clopper--Pearson 95\% CI $[94.8\%, 100\%]$; natural-only \textbf{61/61}, CI $[94.1\%, 100\%]$). Thus $\Delta R_{\mathrm{diag}}^{\mathrm{cal}}$ is a \emph{continuous ranking diagnostic}, not a zero-threshold safety oracle.
(iii) \textbf{Controlled forward-KL reversal \& MC Model Fisher check}: as a mechanistic sanity check, concatenating the 15 top-64 truncated matrices at verified FP64 radius $\alpha{=}0.15$ reverses real forward $\KL_Y$ on \textbf{20/20 pairs} ($4.4\times$--$369\times$ reduction naturally $\to$ $7.1\times$--$243\times$ amplification when the SGD comparator's spectrum is inverted; \Cref{fig:muon-sign}c). Reconciling empirical Fisher against an unbiased Monte-Carlo model-Fisher estimator ($\hat{F}_Y^{\mathrm{MC}}$, $K{=}4$; $K\in\{1,\dots,16\}$ variance audit in Appendix~\ref{app:ksweep}) collapses $\alpha{=}0.05$ actual/predicted KL ratios from $13\times$--$54\times$ (ASR) and $1.9\times$--$4.2\times$ (ChartQA) to \textbf{0.85$\times$--1.41$\times$} ($45/45$ in-sample sign matches).

\begin{figure*}[t]
\centering
\includegraphics[width=0.99\textwidth]{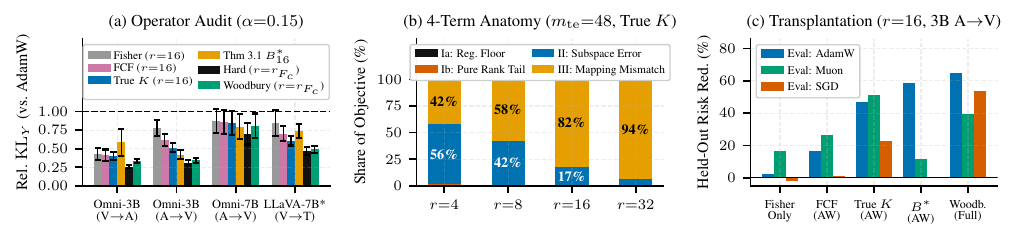}
\caption{\textbf{Operator audit, 4-term error decomposition, and cross-optimizer transplantation ($\alpha{=}0.15$, $r{=}16$, zero shared EMA).} \textbf{(a)} Forward $\KL_Y$ relative to AdamW: at $r{=}16$, \texttt{True-$K_{16}$} outperforms \texttt{Fisher}$_{16}$ and \texttt{FCF}$_{16}$ ($4/4$ settings); among evaluated AdamW maps, \texttt{Hard}$_{\mathrm{full}}$ minimizes pure KL ($4/4$) while \texttt{Woodbury} cuts single-step distortion $12\%$--$70\%$. \textbf{(b)} Exact 4-term decomposition on Omni-3B $\mathrm{A}\!\to\!\mathrm{V}$: Rank Tail (Ib) is negligible ($\le 0.23\%$), whereas Subspace Error (II) and Mapping Mismatch (III) exceed $99\%$. \textbf{(c)} Cross-optimizer $r{=}16$ transplantation: \texttt{True-$K$} beats \texttt{Fisher}/\texttt{FCF} on $33/36$ cells.}
\label{fig:woodbury-transplant}
\end{figure*}

\paragraph{Finding 2: Four-term failure anatomy, off-support non-identifiability, and the practical \texttt{Muon-NS5} gap (\Cref{fig:woodbury-transplant}, \Cref{tab:track3a-hierarchy}).}
Resetting EMA states between $D_{\mathrm{tr}}$ and $D_{\mathrm{te}}$ ($m_{\mathrm{tr}}{=}m_{\mathrm{te}}{=}48 > r_{\max}{=}32$) with FP64 Gram algebra (residual $\le 3.34\!\times\!10^{-14}$, zero negative Term~II) reveals four structural facts:
(i) \textbf{Subspace and mapping mismatch dominate}: at $\lambda{=}0.05$, Rank Tail (Ib) is $\le 0.23\%$ for AdamW \texttt{True-$K_{16}$} ($0.45\%$ on LLaVA Polar-SVD), while Subspace Error (II: $6.5\%$--$37.1\%$) and Mapping Mismatch (III: $62.5\%$--$92.5\%$) exceed $99\%$ of objective error.
(ii) \textbf{Equal-rank coupling vs.\ support rank vs.\ off-support non-identifiability}: at equal rank $r{=}16$, \texttt{Fisher}$_{16}$ and \texttt{WB}$_{16}$ agree within $0.23\%$ on remaining risk, while \texttt{True-$K_{16}$} beats \texttt{Fisher}$_{16}$, \texttt{WB}$_{16}$, and \texttt{FCF}$_{16}$ on $4/4$ settings ($29/32$ probes). At full support ($r{=}r_{F_c}$), \texttt{Hard}$_{\mathrm{full}}$ yields the lowest pure KL among evaluated AdamW maps ($4/4$, $0.77\times$--$0.95\times$ of \texttt{Woodbury}), while \texttt{Woodbury} cuts single-step distortion $\mathcal{D}(B)$ by $12\%$--$70\%$. Crucially, under singular $C_{\mathrm{tr}}$ ($m_{\mathrm{tr}}{=}48 \ll P_{\mathrm{sel}}$), two rank-16 training-optimal maps---pseudoinverse $B^*_{16}$ and Fisher extension $\widetilde{B}_{16} = A_c^{-1/2}U_{16}U_{16}^\top A_c^{-1/2}F_c$---agree within $<10^{-15}$ on training updates yet flip held-out remaining risk from $+27.9\%$ to $-2.3\%$ on Omni-3B $\mathrm{V}\!\to\!\mathrm{A}$ and $+27.1\%$ to $+58.6\%$ on LLaVA-7B (Appendix~\Cref{tab:same-rank-controls}), exposing fundamental off-support non-identifiability.
(iii) \textbf{Practical \texttt{Muon-NS5} diverges sharply from Polar-SVD}: raw \texttt{Muon-NS5} incurs $1.66\times$--$6.96\times$ higher KL than Polar-SVD and \textbf{exceeds AdamW KL on both Omni-3B settings ($2.34\times, 1.71\times$)} while beating AdamW on 7B ($0.70\times, 0.44\times$). Even after matching exact per-matrix Frobenius energy at $\alpha{=}0.15$, \texttt{Muon-NS5} still exceeds Polar-SVD KL by \textbf{4.23$\times$--9.71$\times$} ($4/4$ settings, $32/32$ probes; Appendix~\Cref{tab:same-rank-controls}). Thus exact-Polar identities do not blindly extrapolate to finite-step Newton--Schulz.
(iv) \textbf{Cross-optimizer transplantation}: across all $3\times 3$ calibration-to-target optimizer pairs at $r{=}16$ (Appendix~\Cref{tab:transplantation-v6}), \texttt{True-$K_{16}$} beats \texttt{FCF}$_{16}$ and \texttt{Fisher}$_{16}$ on $33/36$ cells ($23/24$ cross-optimizer).

% =============================================================================
\section{Bidirectional Post-Training Sweeps \& EOS Control}
\label{sec:e2e}
% =============================================================================
\input{table3_v7_auto}
To test whether local operator diagnostics translate into multi-step supervised post-training, we run true-FP32 bidirectional LR sweeps (unified 2D shared trunk, $\text{clip}{=}1.0$, $N{=}80$ eval items, 3 seeds) on \textbf{EuroSAT}~\citep{helber2019eurosat} ($\mathrm{V}\!\to\!\mathrm{A}$, protecting Clean LibriSpeech ASR + MMLU) and speaker-disjoint \textbf{Noisy LibriSpeech}~\citep{panayotov2015librispeech} ($\mathrm{SNR}{=}2\,$dB, $\mathrm{A}\!\to\!\mathrm{V}$, protecting Clean ChartQA + MMLU). We compare Vanilla AdamW, SGD-Momentum, \texttt{Diag-Fisher} AdamW against a \textbf{coordinate-shuffled Diag-Fisher} negative control (identical marginal gate distribution), and \texttt{Muon-NS5} against \texttt{Muon+SpecTR} (\Cref{alg:muon-spectr}, framing \texttt{Muon+SpecTR} strictly as a mechanistic test of spectral damping inside Muon rather than an unconditional SOTA optimizer). We evaluate \textbf{Qwen2.5-Omni-3B} (3-LR sweep: 55 steps on EuroSAT, 45 steps on Noisy-ASR; plus 180-step longer-horizon checks), \textbf{Qwen2.5-Omni-7B} (55-step 3-seed bidirectional sweep), and a \textbf{3-seed 90-step full-trunk EOS stopping intervention}.

\begin{figure*}[t]
\centering
\includegraphics[width=0.99\textwidth]{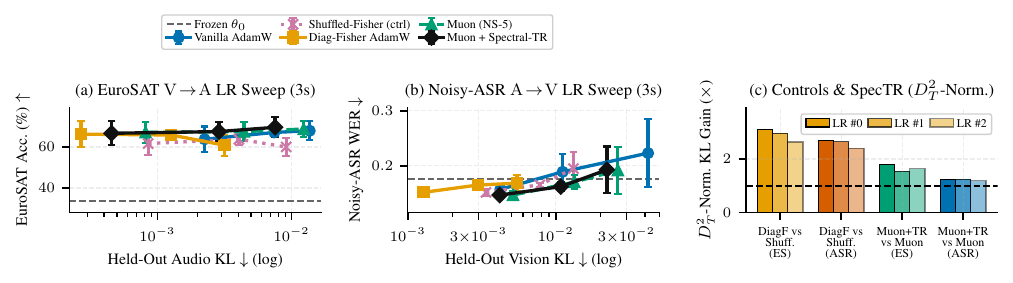}
\caption{\textbf{Bidirectional LR sweeps on Qwen2.5-Omni-3B (true FP32, unified 2D trunk, 3 seeds, $N{=}80$, mean $\pm$ std).} \textbf{(a)} EuroSAT $\mathrm{V}\!\to\!\mathrm{A}$ target accuracy vs.\ audio KL (SGD omitted from log axis due to divergence). \textbf{(b)} Noisy-ASR $\mathrm{A}\!\to\!\mathrm{V}$ WER vs.\ vision KL. \textbf{(c)} Displacement-normalized $\KL/D_T^2$ reduction ratios across all 6 task-LR cells: \texttt{Diag-Fisher} outperforms its coordinate-shuffled control ($2.40\times$--$3.10\times$) and \texttt{Muon+SpecTR} outperforms plain \texttt{Muon-NS5} ($1.19\times$--$1.79\times$) across all cells, while discrete target accuracy shows no consistent gain ($5\text{W}/9\text{T}/4\text{L}$).}
\label{fig:radial-pareto}
\end{figure*}

\begin{figure*}[t]
\centering
\includegraphics[width=0.99\textwidth]{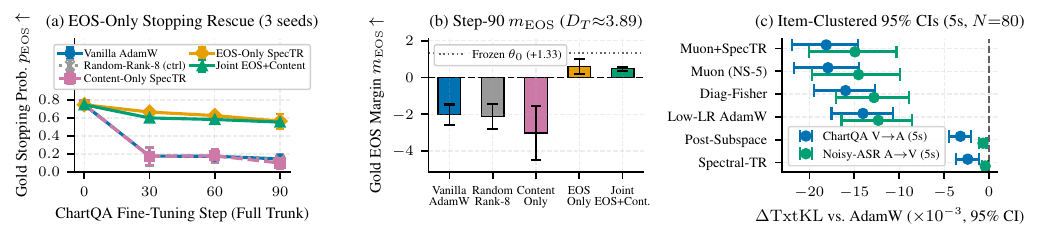}
\caption{\textbf{3-seed 90-step full-trunk EOS intervention and 5-seed auxiliary CIs.} \textbf{(a)} Teacher-forced gold stopping probability $p_{\mathrm{EOS}}$ during ChartQA fine-tuning: \texttt{Vanilla AdamW}, \texttt{Random-Rank-8}, and \texttt{Content-Only SpecTR} collapse $p_{\mathrm{EOS}}$ ($0.748\!\to\!0.10$--$0.15$), while \texttt{EOS-Only SpecTR} preserves $p_{\mathrm{EOS}}$ at $0.565\pm 0.083$. \textbf{(b)} Step-90 stopping logit margin $m_{\mathrm{EOS}}$ at matched $D_T{\approx}3.89$: \texttt{EOS-Only} ($+0.58$) and \texttt{Joint} ($+0.48$) remain positive on $3/3$ seeds, whereas \texttt{Random} ($-2.12$) and \texttt{Content-Only} ($-3.02$) turn negative. \textbf{(c)} Item-clustered 5-seed paired bootstrap 95\% CIs on auxiliary 3B text KL.}
\label{fig:bifurcation-refresh}
\end{figure*}

\paragraph{Finding 3: Separated \texttt{Diag-Fisher} vs.\ \texttt{Muon+SpecTR} gains, external baselines, and long-horizon saturation (\Cref{fig:radial-pareto}, \Cref{tab:track3c-pareto}).}
Because the task-LR cells share the same 3 seeds and 80 evaluation items, all item-clustered bootstrap 95\% CIs ($10^4$ draws) and permutation $p_{\mathrm{MC}}$ values below are \textbf{conditional on the 3 observed seeds} (without multiplicity adjustment), and Vanilla comparisons are reported \emph{after $D_T^2$ normalization} (whereas \texttt{Diag-Fisher vs.\ Shuffled} and \texttt{Muon+SpecTR vs.\ Muon-NS5} have closely matched $D_T$):
(i) \textbf{SGD-Momentum diverges at tiny displacement}: even under $\text{clip}{=}1.0$, SGD collapses by $D_T{=}0.36$ on EuroSAT ($\mathrm{Acc}{=}11.7\%$) and $D_T{=}0.15$ on Noisy-ASR ($\mathrm{WER}{=}1.09$).
(ii) \textbf{Update-space \texttt{Diag-Fisher} improves both KL and discrete targets}: relative to its coordinate-shuffled control at closely matched $D_T$, \texttt{Diag-Fisher} cuts $\mathrm{AudKL}/D_T^2$ by \textbf{2.63$\times$--3.10$\times$} (lowest conditional CI bound $2.19\times$) on 3B EuroSAT and $\mathrm{VisKL}/D_T^2$ by \textbf{2.40$\times$--2.69$\times$} (lowest CI $2.12\times$) on 3B Noisy-ASR ($2.76\times$--$6.05\times$ after $D_T^2$ normalization vs.\ Vanilla). Crucially, unlike \texttt{Muon+SpecTR}, \texttt{Diag-Fisher} also improves discrete targets across most runs: \textbf{27W/4T/5L} vs.\ \texttt{Shuffled} across all 36 bidirectional runs (55 steps on EuroSAT and 7B; 45 steps on 3B Noisy-ASR: $12\text{W}/2\text{T}/4\text{L}$ at 3B, \textbf{15W/2T/1L} at 7B) and \textbf{25W/1T/10L} vs.\ Vanilla ($14\text{W}/0\text{T}/4\text{L}$ at 7B).
(iii) \textbf{\texttt{Muon+SpecTR} lowers KL without discrete-target gains}: relative to plain \texttt{Muon-NS5} at matched $D_T$, Spectral-TR cuts $\mathrm{AudKL}/D_T^2$ by \textbf{1.54$\times$--1.79$\times$} (conditional CIs $[1.41, 1.95]$) and $\mathrm{VisKL}/D_T^2$ by \textbf{1.19$\times$--1.24$\times$} ($[1.13, 1.30]$) on 3B, while discrete targets remain largely tied (\textbf{10W/20T/6L} across 36 3B+7B runs: $5\text{W}/9\text{T}/4\text{L}$ at 3B, $5\text{W}/11\text{T}/2\text{L}$ at 7B).
(iv) \textbf{7B scaling, 180-step static-anchor saturation, and external baselines (\Cref{tab:track3c-pareto}, Appendix~\Cref{tab:phase5-7b-long})}: on \textbf{Qwen2.5-Omni-7B} ($P_{\mathrm{2D}}{=}6.53$B, exact EuroSAT $52.5\%\!\to\!71.7\%$--$77.9\%$; Noisy-ASR WER $0.1617\!\to\!0.1260$--$0.1422$), \texttt{Diag-Fisher} widens its KL advantage over \texttt{Shuffled} to \textbf{4.17$\times$--6.68$\times$} (EuroSAT, lowest CI $3.84\times$) and \textbf{3.55$\times$--4.02$\times$} (Noisy-ASR, lowest CI $2.95\times$; $3.95\times$--$19.7\times$ after $D_T^2$ normalization vs.\ Vanilla), while rank-4 \texttt{Muon+SpecTR} cuts KL \textbf{1.32$\times$--1.94$\times$} (EuroSAT) and \textbf{1.11$\times$--1.23$\times$} (Noisy-ASR) over \texttt{Muon-NS5}. Extending 3B training to \textbf{180 steps} ($3.3\times$ on EuroSAT; $4.0\times$ on Noisy-ASR; 3 seeds, mid-LR) exposes a sharp boundary: on healthy EuroSAT learning ($33.8\%\!\to\!78.3\%$--$81.7\%$ exact match), both \texttt{Diag-Fisher vs.\ Shuffled} (\textbf{2.86$\times$}, $[2.56,3.19]$) and \texttt{Muon+SpecTR vs.\ Muon} (\textbf{1.89$\times$}, $[1.63,2.15]$) persist; on over-trained 180-step Noisy-ASR, \texttt{Diag-Fisher} still cuts $\mathrm{VisKL}/D_T^2$ \textbf{2.51$\times$} ($[2.19,2.92]$) and prevents WER blow-up ($0.170$ vs.\ $0.716$--$0.885$), whereas static $\theta_0$-calibrated rank-8 \texttt{Muon+SpecTR} \textbf{saturates completely at $D_T{=}4.62$} ($1.02\times$, $[0.95,1.12]$, WER $0.818$), showing that static local anchors break down under long-horizon nonstationary drift.
(v) \textbf{Step-matched continual-learning proxy baselines (\texttt{EWC}, \texttt{OGD}, \texttt{Adam-NSCL}; \Cref{tab:track3c-pareto}, Appendix~\Cref{tab:ext-baselines})}: on identical 55-step 3B EuroSAT splits (3 seeds, 24 calibration items), we compare full-coordinate \texttt{Diag-Fisher} against median-normalized loss-space \texttt{EWC} ($\lambda{=}1$, with seed-1 $\lambda{=}10$ sensitivity rather than a full $\lambda$ sweep) and layerwise rank-8 proxy implementations of gradient-space \texttt{OGD} and update-space \texttt{Adam-NSCL} (noting the different parameter budget: full-coordinate diagonal vs.\ rank-8 subspace). Gradient-space \texttt{OGD} suffers severe AdamW preconditioning leakage, amplifying $\mathrm{AudKL}/D_T^2$ $2.2\times$--$5.4\times$ \emph{above} Vanilla AdamW, whereas update-space \texttt{Adam-NSCL} cuts KL $2.66\times$--$8.04\times$ vs.\ \texttt{OGD}. On KL, full-coordinate \texttt{Diag-Fisher} lowers $\mathrm{AudKL}/D_T^2$ by $2.41\times$--$3.02\times$ vs.\ \texttt{Adam-NSCL}, $6.41\times$--$24.3\times$ vs.\ \texttt{OGD}, and $1.06\times$--$2.35\times$ vs.\ \texttt{EWC} ($\lambda{=}1$); on target accuracy, \texttt{Diag-Fisher} exceeds \texttt{EWC} at low/mid LR ($+4.5$--$+7.0$ pts; stronger $\lambda{=}10$ throttles EuroSAT to $56.3\%$--$58.8\%$) while trailing \texttt{EWC}/\texttt{Adam-NSCL} at high LR ($60.8\%$ vs.\ $67.1\%$/$65.8\%$).

\paragraph{Finding 4: Direct 3-seed EOS-only intervention causally controls teacher-forced stopping margin (\Cref{fig:bifurcation-refresh}, Appendix~\Cref{tab:eos-3seeds}).}
Motivated by a single-seed auxiliary probe where \texttt{Vanilla AdamW} suffered runaway ASR truncation ($\mathrm{WER}{=}1.420$, $98.1\%$ insertions; Appendix~\Cref{tab:refresh-2x2}), we run a unified 3-seed full-trunk (1D+2D) 90-step ChartQA intervention ($N{=}80, n_{\mathrm{cal}}{=}32, \mathrm{lr}{=}8\!\times\!10^{-6}$, dual horizons $\{36, 72\}$) comparing \texttt{Vanilla AdamW}, \texttt{Random-Rank-8}, \texttt{Content-Only SpecTR} (EOS masked), \textbf{\texttt{EOS-Only SpecTR}} (calibrated \emph{exclusively} on \texttt{<|im\_end|>}), and \texttt{Joint EOS+Content}. At matched step-90 displacement ($D_T{=}3.88$--$3.89$), \texttt{Vanilla} ($p_{\mathrm{EOS}}{=}0.146, m_{\mathrm{EOS}}{=}{-}2.03$), random rank-8 ($0.139, {-}2.12$), and \texttt{Content-Only} ($0.101, {-}3.02$) collapse the teacher-forced stopping boundary relative to frozen $\theta_0$ ($0.748, {+}1.33$), whereas \textbf{\texttt{EOS-Only SpecTR}} rescues $p_{\mathrm{EOS}}$ to \textbf{0.565$\pm$0.083} and flips $m_{\mathrm{EOS}}$ positive on \textbf{3/3 seeds} to \textbf{${+}$0.58$\pm$0.41} ($+2.61$ logits; \texttt{Joint}: $0.555, {+}0.48$). Across all 18 endpoints, $17/18$ kept $0\%$ truncation (WER $0.019$--$0.035$), with the sole truncated run occurring in \texttt{Content-Only} seed 3 ($2.5\%$ truncated, $\mathrm{WER}_{36}{=}0.055\!\to\!\mathrm{WER}_{72}{=}0.111$). Because Vanilla did not reproduce runaway free-decoding collapse here, this probe establishes causal control of \emph{teacher-forced stopping margin} within this 3-seed 90-step regime rather than universal decoding rescue.

% =============================================================================
\section{Related Work, Compute Overhead, Limitations, and Conclusion}
\label{sec:related}
% =============================================================================
\paragraph{Related Work.}
Fisher-regularized~\citep{kirkpatrick2017ewc} and orthogonal-projection continual learning~\citep{farajtabar2020ogd,yu2020pcgrad,saha2023sgp} has been extended to multimodal LLMs~\citep{peng2025modgap,wu2025mdgd,wei2025intrainter,wang2026caam,colasurdo2026cmforget} and audio-video generative RL~\citep{zhang2026omninft,xu2026avgrpo,yang2026arr,gair2026magihuman}. Classical second-order and memory-efficient optimizers---including K-FAC~\citep{martens2015kfac}, Shampoo~\citep{gupta2018shampoo}, and Adafactor~\citep{shazeer2018adafactor}---approximate target-task Fisher or factored second-moment curvature to precondition \emph{target} descent. By contrast, our diagnostic operator $K_{X\to Y} = F_Y^{1/2} C_X F_Y^{1/2}$ couples \emph{protected} curvature $F_Y$ with the optimizer's actual update covariance $C_X$. Concurrent work documented Adam preconditioning leakage out of projected subspaces~\citep{wang2021adamnscl,chavan2026sst,chen2026overrefusal}; we complement those studies with an exact fixed-rank four-term error anatomy, off-support non-identifiability, and an empirical audit of continuous spectral flattening vs.\ practical 5-step Muon~\citep{jordan2024muon,bernstein2024oldopt}.

\paragraph{Subprocess-Isolated Compute Cost \& Practical Guidance.}
Benchmarking each arm in an isolated CUDA process on 1$\times$B200 (Qwen2.5-Omni-3B, true FP32, Appendix~\Cref{tab:step-timing}) measures \texttt{Vanilla AdamW} at $813\,$ms/step ($59.2\,$GiB), \texttt{Diag-Fisher} at $845\,$ms ($+4.0\%$, $80.1\,$GiB, $11.0\,$s cal.), \texttt{Muon-NS5} at $3{,}120\,$ms ($41.1\,$GiB), and GPU-resident \texttt{Muon+SpecTR} ($r{=}8$) at $3{,}348\,$ms ($+7.3\%$ over plain Muon, $134.8\,$GiB; CPU offloading trades VRAM for latency). Practically: (1) use $\Delta R_{\mathrm{diag}}^{\mathrm{cal}}$ as a continuous ranking diagnostic rather than a zero-threshold classifier or unconditional NS-5 predictor; (2) full-support hard projection minimizes single-step KL while smooth Fisher shrinkage cuts single-step distortion $12\%$--$70\%$; and (3) include EOS tokens in Fisher calibration.

\paragraph{Limitations.}
(1) \Cref{thm:capacity} governs local quadratic risk under fixed linear maps without guaranteeing universal per-instance KL ordering, zero duality gap for hard budgets, or unique off-support extension under singular $C_{\mathrm{tr}}$. (2) \Cref{cor:cert} is strictly same-$K$, zero-threshold natural-negative recall is low ($14.3\%$), and 5-step \texttt{Muon-NS5} exceeds Polar-SVD KL $4.2\times$--$9.7\times$ even at matched energy. (3) Our experiments target supervised post-training of multimodal LLMs/VLMs rather than generative diffusion or RLHF/GRPO; \texttt{Muon+SpecTR} shows no consistent discrete-target gain and saturates under long-horizon over-training ($D_T{=}4.62$), whereas \texttt{Diag-Fisher} improves targets in most shuffled/vanilla comparisons while trading high-LR EuroSAT accuracy against \texttt{EWC}/\texttt{Adam-NSCL} proxies; in a high-LR PathVQA negative control (Appendix~\ref{app:pathvqa}) under binary class collapse, coordinate-shuffled gating matched or beat aligned gating, confirming that diagonal gating degrades to scalar shrinkage when optimization collapses; and our 3-seed EOS probe establishes teacher-forced stopping-margin control without reproducing runaway free-decoding truncation.

\paragraph{Conclusion.}
Cross-modal forgetting in multimodal LLM post-training is co-determined locally by protected curvature $F_Y$ and how the optimizer distributes update energy across the singular spectrum. Through $K_{X\to Y}$, our diagnostic framework separates rank truncation from subspace/mapping mismatch, exposes off-support non-identifiability and the practical \texttt{Muon-NS5} gap, characterizes continuous spectral flattening as a ranking diagnostic bounded by off-diagonal coupling, and demonstrates consistent KL preservation and causal teacher-forced EOS control in supervised post-training.

\clearpage
\section*{Impact Statement}
This work advances the theoretical and empirical understanding of cross-modal forgetting during supervised post-training of unified multimodal LLMs. By diagnosing when optimizers induce degradation of non-target modalities or stopping-boundary drift, our findings can improve the reliability of adapting multimodal foundation models. We foresee no direct negative societal impacts beyond standard dual-use considerations of multimodal fine-tuning.

\section*{AI Disclosure Statement}
Large language models were used as assistive tools during this project for boilerplate experiment scripting, offline verification scaffolding, LaTeX formatting, and copy-editing. All theoretical derivations, experimental designs, statistical analyses, empirical claims, and final manuscript text were independently audited, verified against raw experimental artifacts, and approved by the authors, who take full responsibility for all content.

\bibliography{references}
\bibliographystyle{icml2027}

%%%%%%%%%%%%%%%%%%%%%%%%%%%%%%%%%%%%%%%%%%%%%%%%%%%%%%%%%%%%%%%%%%%%%%%%%%%%%%%
% APPENDIX
%%%%%%%%%%%%%%%%%%%%%%%%%%%%%%%%%%%%%%%%%%%%%%%%%%%%%%%%%%%%%%%%%%%%%%%%%%%%%%%
\clearpage
\appendix

\section{Proofs of Theoretical Results}
\label{app:proofs}

\subsection{Proof of \Cref{thm:capacity} (Fixed-Rank Optimal Map, Exact 4-Term Decomposition, and Woodbury Limit)}
\begin{proof}
Expanding the regularized objective with $A = F_Y + \lambda H \succ 0$ and cycling the trace yields
\begin{align*}
\mathcal{R}(B) + \lambda\mathcal{D}(B)
&= \tr\!\bigl((I-B)^\top F_Y (I-B) C_X\bigr) \\
&\quad + \lambda\tr(B^\top H B C_X) \\
&= \tr(F_Y C_X) - 2\tr(B^\top F_Y C_X) \\
&\quad + \tr(B^\top A B C_X) \\
&= \tr(F_Y C_X) - \|Z\|_F^2 + \|L - Z\|_F^2,
\end{align*}
where $L := A^{1/2} B C_X^{1/2}$ and $Z := A^{-1/2} F_Y C_X^{1/2}$.
Since $\rank(L) \le \rank(B) \le r$, Eckart--Young--Mirsky yields $\min_{\rank(L)\le r}\|L-Z\|_F^2 = \sum_{i>r}\sigma_i^2(Z) = \|Z\|_F^2 - \sum_{i=1}^r \sigma_i^2(Z)$, attained by $B_r^* = A^{-1/2} Z_r C_X^{\dagger/2}$ (valid even when $C_X$ is singular since $\operatorname{row}(Z)\subseteq\operatorname{range}(C_X^{1/2})$). Weak duality and Cauchy--Schwarz give the budget lower bound and target-distortion inequality.

For the 4-term decomposition \eqref{eq:four-term}, orthogonality of $L - P_V Z \in V$ and $(I-P_V)Z \in V^\perp$ gives $\|L-Z\|_F^2 = \|L-P_V Z\|_F^2 + \|Z\|_F^2 - \|P_V Z\|_F^2$. Writing $\|Z\|_F^2 = \sum_{i\le r}\sigma_i^2(Z) + \sum_{i>r}\sigma_i^2(Z)$ yields:
\begin{align*}
&\mathcal{R}(B)+\lambda\mathcal{D}(B) = \bigl(\tr(F_Y C_X) - \|Z\|_F^2\bigr) + \sum_{i>r}\sigma_i^2(Z) \\
&\quad + \Bigl(\sum_{i=1}^r \sigma_i^2(Z) - \|P_V Z\|_F^2\Bigr) + \|L - P_V Z\|_F^2.
\end{align*}
Here $\tr(F_Y C_X)-\|Z\|_F^2 = \tr(C_X^{1/2} F_Y^{1/2}(I - F_Y^{1/2} A^{-1} F_Y^{1/2}) F_Y^{1/2} C_X^{1/2}) \ge 0$ since $A = F_Y + \lambda H \succ F_Y$, and $\sum_{i=1}^r \sigma_i^2(Z) - \|P_V Z\|_F^2 \ge 0$ by Ky Fan's variational principle whenever $\dim(V) = \rank(A^{1/2} B) \le r$. For $r=P$, $Z_P = Z$ gives $L = Z \implies A^{1/2} B C_X^{1/2} = A^{-1/2} F_Y C_X^{1/2}$, so $B^*_\infty = A^{-1} F_Y$ on $\operatorname{range}(C_X)$ and $(I - B^*_\infty) = (F_Y + \lambda H)^{-1}(\lambda H) = (H + \gamma F_Y)^{-1} H$ with $\gamma = \lambda^{-1}$.
\end{proof}

\subsection{Proof of \Cref{thm:muon-sign} and \Cref{cor:cert} (Spectral-Flattening Diagnostic Identity \& Off-Diagonal Bound)}
\begin{proof}
Since $w_q(i) = \sigma_i^q / Z_q^{1/2}$ with $Z_q := \sum_{j=1}^k \sigma_j^{2q}$, differentiating yields $\frac{\partial w_q(i)}{\partial q} = (\log\sigma_i - \mu_q) w_q(i)$ where $\mu_q = \sum_j p_q(j)\log\sigma_j$ and $p_q(j) = w_q(j)^2$. By symmetry of $K_{\mathrm{mode}}$,
\begin{align*}
\frac{\partial R_{\mathrm{full}}}{\partial q}
&= 2\, w_q^\top K_{\mathrm{mode}} \frac{\partial w_q}{\partial q} \\
&= 2\, w_q^\top K_{\mathrm{mode}} \bigl(\operatorname{diag}(\log\sigma) - \mu_q I\bigr) w_q.
\end{align*}
For the diagonal term, $\frac{\partial p_q(i)}{\partial q} = 2 p_q(i)(\log\sigma_i - \mu_q)$, so $\frac{\partial R_{\mathrm{diag}}}{\partial q} = 2\sum_i p_q(i) a_i (\log\sigma_i - \mu_q) = 2\Cov_{p_q}(a_i, \log\sigma_i)$. Integrating over $q\in[0,1]$ yields $\Delta R_{\mathrm{diag}} = 2\int_0^1 \Cov_{p_q}(a,\log\sigma)\,dq$.

For \Cref{cor:cert}, writing $K_{\mathrm{mode}} = \operatorname{diag}(a) + E$ with symmetric $E$ gives
\begin{align*}
\bigl|\Delta R_{\mathrm{full}} - \Delta R_{\mathrm{diag}}\bigr|
&= \bigl|w_1^\top E w_1 - w_0^\top E w_0\bigr| \\
&= \bigl|(w_1 - w_0)^\top E (w_1 + w_0)\bigr| \\
&\le \|E\|_{\mathrm{op}}\|w_1 - w_0\|_2 \|w_1 + w_0\|_2.
\end{align*}
Since $\|w_1\|_2 = \|w_0\|_2 = 1$, $\|w_1 - w_0\|_2^2 \|w_1 + w_0\|_2^2 = (2 - 2\langle w_1, w_0\rangle)(2 + 2\langle w_1, w_0\rangle) = 4(1 - \langle w_1, w_0\rangle^2)$, giving $|w_1^\top E w_1 - w_0^\top E w_0| \le 2\|E\|_{\mathrm{op}}\sqrt{1 - \langle w_1, w_0\rangle^2}$.
\end{proof}

\subsection{Structured Null-Space Preservation vs.\ Non-Commutation}
\begin{lemma}[Structured Left-Null-Space Preservation vs.\ Non-Commutation]
\label{lem:nullspace}
Let $U_L \in \R^{m\times r_s}$ ($U_L^\top U_L = I_{r_s}$) and $P_L := I_m - U_L U_L^\top$. If $U_L^\top M = 0$, then both compact-SVD $\Polar(M)$ and any odd polynomial Newton--Schulz map $\mathcal{N}_T(M) = q_T(MM^\top)M$ satisfy $U_L^\top \Polar(M) = 0$ and $U_L^\top \mathcal{N}_T(M) = 0$ (removing $r_s n$ scalar DOFs), yet in general $\Polar(P_L M) \neq P_L \Polar(M)$.
\end{lemma}
\begin{proof}
From $U_L^\top M = 0$ and $M = \sum_{j=1}^k \sigma_j u_j v_j^\top$ ($\sigma_j>0$), $0 = U_L^\top M v_j = \sigma_j U_L^\top u_j \implies U_L^\top u_j = 0$ for all $j\le k$. Thus $U_L^\top \Polar(M) = 0$ and $U_L^\top \mathcal{N}_T(M) = 0$. Empirically on Qwen2.5-Omni-3B, NS-5 max left-null leakage is $2.91$--$4.35\!\times\!10^{-6}$ despite $9.1\%$--$13.3\%$ Polar non-commutation. For non-commutation, $M = \begin{psmallmatrix} 1 & 1 \\ 0 & 1 \end{psmallmatrix}$ and $P_L = \operatorname{diag}(0,1)$ give $\Polar(P_L M) = \begin{psmallmatrix} 0 & 0 \\ 0 & 1 \end{psmallmatrix} \neq \frac{1}{\sqrt{5}}\begin{psmallmatrix} 0 & 0 \\ -1 & 2 \end{psmallmatrix} = P_L \Polar(M)$.
\end{proof}

\section{Cross-Architecture Modality Separation \& Random-Geometry Controls}
\label{app:msr}
To verify that gradient subspace separation is not an artifact of high-dimensional random geometry, we evaluated null controls (random sample-label permutation, random LLM-trunk initialization, same-modality disjoint splits, sign-permuted gradients, and spectrum-matched random subspaces) alongside task-prompt and matched-content probes (using geometric mean of within-modality overlaps over arithmetic mean of the four cross-modality overlaps). On Qwen2.5-Omni-7B, task-prompt $\mathrm{MSR}_{\mathrm{sub}}$ reaches $8.83\times$--$16.08\times$ (within-modality overlap $0.0418$--$0.0463$; random label permutation $0.989$--$0.994\times$) and matched-content probes yield $2.35\times$--$7.21\times$ ($0.113$--$0.156$; random label permutation $0.992$--$0.995\times$). On Qwen2.5-Omni-3B, random LLM-trunk initialization still produces $6.13\times$--$12.82\times$ due to modality encoders while absolute overlap remains small, motivating our shift to absolute Effective Interference Spectra (\Cref{sec:setup,sec:theory}).

\section{Precision Hygiene, Exact Formulas, Mixed Controls, and Negative Controls}
\label{app:precision}
\paragraph{Precision, independence, \& exact formulas.}
All mechanism audits (\Cref{sec:audit}) and end-to-end suites (\Cref{sec:e2e}) execute in true FP32 weights, gradients, and optimizer states. Operator audits construct exact joint Gram matrices via 1-pass column-chunked FP64 accumulation ($\text{max\_gram\_err} \le 1.37\times 10^{-12}$, max 4-term residual $\le 3.34\times 10^{-14}$; all 1,152 Gram update rows unit-normalized via chunked FP64 norm with max error $\le 7.73\times 10^{-8}$; all forward-KL perturbations verified post-write at FP64 radius $\alpha{=}0.1500 \pm 1.5\times 10^{-8}$, whereas forward logits and KL summation remain FP32---yielding $41/2{,}880$ tiny negative per-item KLs down to $-3.51\!\times\!10^{-7}$ whose zero-clamping shifts reversal ratios by $\le 0.22\%$ with $20/20$ unchanged) and reset EMA states ($m{=}0, v{=}0$) before every sign-audit trajectory and between $D_{\mathrm{tr}}$ and $D_{\mathrm{te}}$. Layerwise streaming Brand SVD maintains orthogonality error $\le 2.78\times 10^{-6}$ (Frobenius) and $\le 1.44\times 10^{-6}$ ($\ell_\infty$). Exact diagonal-Fisher gates: auxiliary full-trunk suites used mean-normalized $g_j = (1 + 2 F_{jj}/\operatorname{mean}(F))^{-1}$; unified 2D-trunk LR sweeps use strided-subsample (\texttt{flatten()[::4]}) median-normalized $g_j = (1 + F_{jj}/(\operatorname{median}_{\text{sub}}(F)+10^{-12}))^{-1}$ with unified $\text{clip\_grad\_norm}=1.0$. On EuroSAT ($\mathrm{V}\!\to\!\mathrm{A}$), free-decoding accuracy over $\text{max\_new\_tokens}{=}16$ uses case-insensitive substring/exact class-name matching alongside continuous teacher-forced NLL tracking.

\paragraph{Mixed-set sign-audit controls.}
\label{tab:signlaw-full}
When pooling natural ($120$) and tail-inverted ($120$) probes per setting ($1{,}200$ total), spectrum-only invariance baselines (Spectral Entropy and Stable Rank) yield AUROC $0.48$--$0.51$ by design, whereas $\Delta R_{\mathrm{diag}}^{\mathrm{cal}}$ yields mixed AUROC $0.969$--$1.000$ and mixed Spearman $\rho{=}0.927$--$0.985$. Because mixed sign accuracy ($96.83\%$, $1{,}162/1{,}200$) exceeds a trivial intervention-label baseline ($96.67\%$, $1{,}160/1{,}200$) by only $+0.17$ pp, we report natural-only ranking (\Cref{tab:signlaw-oos}) as the primary out-of-sample metric. On natural-only records, spectrum-only baselines yield AUROC $0.21$--$0.62$ on $4/5$ settings and $0.886/0.881$ on Qwen2.5-VL-7B (which has only $2$ natural negatives).

\subsection{PathVQA High-LR Gating Negative Control}
\label{app:pathvqa}
On Qwen2.5-Omni-3B PathVQA ($\mathrm{V}\!\to\!\mathrm{A}$, high-LR regime using a joint $(F_X, F_Y)$ diagonal gate combined with hard projection rather than our pure median-normalized diagonal gate), binary Y/N accuracy suffers class collapse ($0.50$ across all fine-tuned arms vs.\ $0.575$ frozen), and coordinate-shuffled gating matches or beats aligned gating at matched radii ($s{=}2.0$: $\mathrm{AudKL}=0.0148$ vs.\ $0.0241$), showing that gating acted largely via scalar shrinkage in that collapsed high-LR regime---in contrast to our unified bidirectional sweeps (\Cref{fig:radial-pareto}), where pure \texttt{Diag-Fisher} beats \texttt{Shuffled-Diag-Fisher} across all 6 task-LR cells ($2.40\times$--$3.10\times$) at matched $D_T$.

\section{Monte-Carlo Model Fisher $K$-Sweep Variance Audit}
\label{app:ksweep}
To quantify the Monte-Carlo estimation variance of the unbiased token-averaged model-Fisher estimator $\hat{F}_Y^{\mathrm{MC}}$ used in \Cref{sec:audit}, we draw $K_{\max}{=}16$ independent samples $\hat{y}_t \sim p_{\theta_0}(\cdot|x, y_{<t})$ per held-out item in true FP32 on Qwen2.5-Omni-3B ($\mathrm{V}\!\to\!\mathrm{A}$ and $\mathrm{A}\!\to\!\mathrm{V}$, $n_{\mathrm{held}}{=}48$) and Qwen2.5-Omni-7B ($\mathrm{V}\!\to\!\mathrm{A}$, $n_{\mathrm{held}}{=}36$), and evaluate disjoint $K$-draw blocks for $K \in \{1, 2, 4, 8, 16\}$ against actual forward-pass $\KL_Y$ at $\alpha{=}0.05$ (\Cref{tab:ksweep}). Whereas sequence-mean empirical Fisher underpredicts actual KL by $21\times$--$57\times$ on ASR, $\hat{F}_Y^{\mathrm{MC}}$ converges smoothly at the theoretical $1/\sqrt{K}$ rate to $0.93\times$--$1.14\times$ on 3B ($1.17\times$--$1.47\times$ on 7B) by $K{=}16$, confirming that $K{=}4$ already resolves the order-of-magnitude empirical-vs-model Fisher discrepancy while exhibiting $18\%$--$56\%$ per-setting MC standard error.

\begin{table*}[t]
\centering
\caption{\textbf{Monte-Carlo Model Fisher $K$-sweep ($K \in \{1, 4, 16\}$) actual/predicted KL ratios and analytic relative MC standard errors at $\alpha{=}0.05$ (true FP32).} Disjoint block means $\pm$ std across $16/K$ independent draw blocks show textbook $1/\sqrt{K}$ variance reduction, collapsing empirical-Fisher underprediction ($21\times$--$57\times$ on ASR) to $\approx 1\times$.}
\label{tab:ksweep}
\scriptsize
\setlength{\tabcolsep}{2.4pt}
\begin{tabular}{llcccc}
\toprule
Setting ($n$) & Optimizers & Emp.\ Ratio & $K{=}1$ Ratio (SE) & $K{=}4$ Ratio (SE) & $K{=}16$ Ratio (SE) \\
\midrule
3B $\mathrm{V}\!\to\!\mathrm{A}$ (48) & SGD / AdamW & 30.1 / 22.1$\times$ & 1.13$\pm$.47 (47\%) / 1.43$\pm$.72 (112\%) & 0.96$\pm$.11 (24\%) / 1.10$\pm$.43 (56\%) & \textbf{0.96} (12\%) / \textbf{0.93} (28\%) \\
3B $\mathrm{V}\!\to\!\mathrm{A}$ (48) & NS-5 / SVD & 21.3 / 23.1$\times$ & 1.20$\pm$.38 (36\%) / 1.23$\pm$.41 (35\%) & 1.11$\pm$.13 (18\%) / 1.12$\pm$.15 (18\%) & \textbf{1.09} (8.9\%) / \textbf{1.11} (8.9\%) \\
3B $\mathrm{A}\!\to\!\mathrm{V}$ (48) & SGD / AdamW & 1.4 / 2.2$\times$ & 1.21$\pm$.78 (42\%) / 1.48$\pm$.87 (39\%) & 1.04$\pm$.38 (21\%) / 1.31$\pm$.54 (19\%) & \textbf{0.94} (11\%) / \textbf{1.14} (9.7\%) \\
3B $\mathrm{A}\!\to\!\mathrm{V}$ (48) & NS-5 / SVD & 1.7 / 1.6$\times$ & 1.39$\pm$.88 (42\%) / 1.33$\pm$.85 (42\%) & 1.21$\pm$.46 (21\%) / 1.16$\pm$.44 (21\%) & \textbf{1.09} (11\%) / \textbf{1.04} (11\%) \\
7B $\mathrm{V}\!\to\!\mathrm{A}$ (36) & SGD / AdamW & 30.2 / 50.9$\times$ & 1.43$\pm$.67 (53\%) / 1.80$\pm$.77 (57\%) & 1.19$\pm$.20 (26\%) / 1.55$\pm$.41 (28\%) & \textbf{1.17} (13\%) / \textbf{1.47} (14\%) \\
7B $\mathrm{V}\!\to\!\mathrm{A}$ (36) & NS-5 / SVD & 56.8 / 41.2$\times$ & 1.68$\pm$1.10 (56\%) / 1.50$\pm$.83 (52\%) & 1.38$\pm$.44 (28\%) / 1.33$\pm$.52 (26\%) & \textbf{1.29} (14\%) / \textbf{1.21} (13\%) \\
\bottomrule
\end{tabular}
\end{table*}

\begin{table*}[t]
\centering
\caption{\textbf{Full 3-seed Qwen2.5-Omni-7B bidirectional LR sweep (55 steps, $P_{\mathrm{2D}}{=}6.53$B, archived item IDs \& exact match) and Qwen2.5-Omni-3B 180-step longer-horizon suite (mid-LR).} Ratios report item-clustered ($N{=}80$, $10^4$ draws) bootstrap 95\% CIs on $\mathrm{KL}/D_T^2$ reduction. $^\ddagger$At 180 steps mid-LR, Noisy-ASR enters over-training ($D_T{=}3.05$--$4.62$; Vanilla WER $0.885$, Shuffled $0.716$, Muon-NS5 $0.769$).}
\label{tab:phase5-7b-long}
\scriptsize
\setlength{\tabcolsep}{3.4pt}
\begin{tabular}{lcccccc}
\toprule
Suite \& LR Cell & \texttt{Diag/Shuf} [95\% CI] & \texttt{Diag/Van} & \texttt{SpecTR/Muon} [95\% CI] & \texttt{Diag} Target & \texttt{SpecTR} Target & Discrete W/T/L \\
\midrule
7B EuroSAT lr\#0 & \textbf{6.68$\times$} [6.40, 7.00] (3/3) & 19.71$\times$ & \textbf{1.32$\times$} [1.27, 1.38] (3/3) & 75.8\% ex. & 75.4\% ex. & 0W/3T/0L \\
7B EuroSAT lr\#1 & \textbf{4.17$\times$} [3.84, 4.49] (3/3) & 6.70$\times$ & \textbf{1.94$\times$} [1.82, 2.08] (3/3) & 71.7\% ex. & 77.9\% ex. & 0W/3T/0L \\
7B EuroSAT lr\#2 & \textbf{4.63$\times$} [4.16, 5.10] (3/3) & 6.47$\times$ & \textbf{1.68$\times$} [1.59, 1.78] (3/3) & 77.9\% ex. & 75.8\% ex. & 0W/2T/1L \\
7B Noisy-ASR lr\#0 & \textbf{4.00$\times$} [3.27, 4.74] (3/3) & 3.95$\times$ & \textbf{1.23$\times$} [1.14, 1.31] (3/3) & 0.1260 WER & 0.1269 WER & 1W/2T/0L \\
7B Noisy-ASR lr\#1 & \textbf{3.55$\times$} [2.95, 4.17] (3/3) & 5.47$\times$ & \textbf{1.13$\times$} [1.06, 1.21] (3/3) & 0.1265 WER & 0.1273 WER & 1W/1T/1L \\
7B Noisy-ASR lr\#2 & \textbf{4.02$\times$} [3.30, 5.04] (3/3) & 7.27$\times$ & \textbf{1.11$\times$} [1.04, 1.19] (3/3) & 0.1381 WER & 0.1298 WER & 2W/0T/1L \\
\midrule
3B 180-step EuroSAT & \textbf{2.86$\times$} [2.56, 3.19] (3/3) & 3.80$\times$ & \textbf{1.89$\times$} [1.63, 2.15] (3/3) & 79.6\% ex. & 81.7\% ex. & 1W/1T/1L \\
3B 180-step Noisy-ASR & \textbf{2.51$\times$} [2.19, 2.92] (3/3) & 2.82$\times$ & 1.02$\times$ [0.95, 1.12] (1/3) & 0.1696 WER$^\ddagger$ & 0.8176 WER$^\ddagger$ & 0W/0T/3L \\
\bottomrule
\end{tabular}
\end{table*}

\begin{table*}[t]
\centering
\caption{\textbf{Step-matched 55-step continual-learning proxy baselines (\texttt{EWC}, \texttt{OGD}, \texttt{Adam-NSCL}) on Qwen2.5-Omni-3B EuroSAT ($\mathrm{V}\!\to\!\mathrm{A}$, 3 seeds, identical splits/calibration to \Cref{tab:track3c-pareto}).} \texttt{OGD} and \texttt{Adam-NSCL} are layerwise rank-8 proxy implementations (24 calibration items); \texttt{EWC} uses median-normalized diagonal Fisher ($\lambda{=}1$). Ratios report $\mathrm{AudKL}/D_T^2$ reductions with item-clustered 95\% CIs conditional on the 3 observed seeds (full-coordinate \texttt{Diag-Fisher} vs.\ rank-8 proxies). Seed-1 strong-EWC ($\lambda{=}10$) sensitivity lowers EuroSAT $\mathrm{AudKL}/D_T^2$ to $0.00025$--$0.00059$ while throttling target accuracy to $56.3\%$--$58.8\%$ ($D_T{=}0.30$--$0.92$).}
\label{tab:ext-baselines}
\scriptsize
\setlength{\tabcolsep}{3.2pt}
\begin{tabular}{lccccccc}
\toprule
EuroSAT LR & \texttt{Diag/EWC} [95\% CI] & \texttt{Diag/OGD} [95\% CI] & \texttt{Diag/NSCL} [95\% CI] & \texttt{NSCL/OGD} & \texttt{EWC} Acc & \texttt{NSCL} Acc & \texttt{Diag} Acc \\
\midrule
lr\#0 ($2\text{e-}6$) & \textbf{2.35$\times$} [2.10, 2.65] & \textbf{24.3$\times$} [18.9, 30.9] & \textbf{3.02$\times$} [2.60, 3.56] & 8.04$\times$ (3/3) & 61.7\% & 63.7\% & \textbf{66.2\%} \\
lr\#1 ($5\text{e-}6$) & \textbf{1.28$\times$} [1.19, 1.39] & \textbf{22.0$\times$} [17.6, 27.4] & \textbf{2.78$\times$} [2.29, 3.26] & 7.89$\times$ (3/3) & 58.8\% & \textbf{68.3\%} & 65.8\% \\
lr\#2 ($9\text{e-}6$) & 1.06$\times$ [0.96, 1.18] & \textbf{6.41$\times$} [4.86, 8.59] & \textbf{2.41$\times$} [2.10, 2.79] & 2.66$\times$ (3/3) & \textbf{67.1\%} & 65.8\% & 60.8\% \\
\bottomrule
\end{tabular}
\end{table*}

\section{Complete Appendix Tables: Transplantation, Equal-Rank Controls, Model Fisher, EOS Intervention, Timing, and Auxiliary Suites}
\label{app:phase1}
\label{app:refresh}
Tables~\ref{tab:ksweep}--\ref{tab:refresh-2x2} provide full tabular backing for Sections~\ref{sec:audit}--\ref{sec:related}: the MC Model Fisher $K$-sweep (\Cref{tab:ksweep}), full 3-seed 7B bidirectional and 3B 180-step suites (\Cref{tab:phase5-7b-long}), external continual-learning baselines (\Cref{tab:ext-baselines}), exact $3\times 3$ cross-optimizer transplantation (\Cref{tab:transplantation-v6}), equal-rank Hard-vs-Soft and off-support controls (\Cref{tab:same-rank-controls}), unbiased MC Model Fisher reconciliation (\Cref{tab:model-fisher}), the 3-seed full-trunk EOS intervention (\Cref{tab:eos-3seeds}), subprocess-isolated step latency and GiB VRAM benchmarks (\Cref{tab:step-timing}), and auxiliary multi-seed 3B, 7B, and 90-step refresh suites (\Cref{tab:phase1-multiseed,tab:phase1-7b,tab:refresh-2x2}).
\input{table_v7_appendix_auto}

\end{document}

%% file: tables_v7_auto.tex
\begin{table*}[t]
\centering
\caption{\textbf{Out-of-sample natural-update sign audit across four backbones (true FP32, independent EMA-reset probes, fixed $\theta_0$).} Each row evaluates $8$ independent 3-step momentum trajectories ($m{=}0$ reset before each) across $15$ selected 2D matrices ($120$ natural updates; $n_{\mathrm{cal}}{=}64, n_{\mathrm{held}}{=}48$). We report \textbf{natural-only} AUROC with stratified trajectory-cluster bootstrap 95\% CIs ($10^4$ draws; $^\dagger$settings with $2$--$3$ natural negatives have $89.8\%$--$89.9\%$ non-degenerate draws), natural Spearman $\rho$, PR-AUC, calibration-selected precision/coverage via \Cref{cor:cert}, and the controlled top-64 truncated forward-KL reversal sanity check ($4$ probes $\times 48$ items, $\alpha{=}0.15$). Zero-threshold natural-negative recall is $14.3\%$ ($5/35$) because $29/35$ natural negatives are off-diagonal flips. Full mixed/spectrum-entropy controls appear in Appendix~\ref{app:precision}.}
\label{tab:signlaw-oos}
\footnotesize
\setlength{\tabcolsep}{2.2pt}
\begin{tabular}{lcccccc}
\toprule
Model \& Dir. & Nat.\ Neg (OffD) & Nat.\ AUROC [95\% CI] & Nat.\ $\rho$ & PR-AUC & Cal.\ Sel.\ (Cov, Prec) & Trunc.\ KL Rev. \\
\midrule
\textbf{LLaVA-1.5-7B} ($\mathrm{V}\!\to\!\mathrm{T}$) & 12/120 (8) & \textbf{0.825} [0.702, 0.943] & 0.905 & 0.557 & 9/240 (3.8\%, 100\%) & 9.3$\times$$\to$7.1$\times$ \\
Omni-3B ($\mathrm{V}\!\to\!\mathrm{A}$) & 5/120 (5) & \textbf{0.946} [0.806, 1.000] & 0.931 & 0.672 & 20/240 (8.3\%, 100\%) & 369$\times$$\to$186$\times$ \\
Omni-3B ($\mathrm{A}\!\to\!\mathrm{V}$)$^\dagger$ & 3/120 (3) & \textbf{0.997} [0.990, 1.000] & 0.967 & 0.917 & 29/240 (12.1\%, 100\%) & 292$\times$$\to$243$\times$ \\
Omni-7B ($\mathrm{V}\!\to\!\mathrm{A}$) & 13/120 (11) & \textbf{0.769} [0.737, 0.809] & 0.862 & 0.271 & 5/240 (2.1\%, 100\%) & 4.4$\times$$\to$8.2$\times$ \\
VL-7B ($\mathrm{V}\!\to\!\mathrm{T}$)$^\dagger$ & 2/120 (2) & \textbf{0.737} [0.656, 0.832] & 0.917 & 0.045 & 6/240 (2.5\%, 100\%) & 14.2$\times$$\to$8.4$\times$ \\
\midrule
\textbf{Pooled Strat.\ (600)} & \textbf{35/600 (29)} & \textbf{0.833 [0.776, 0.882]} & \multicolumn{2}{c}{\textit{LOSO: 0.813--0.869}} & \textbf{69/1,200 (5.8\%, $\ge$94.8\%)} & \textbf{20/20 rev.} \\
\bottomrule
\end{tabular}
\end{table*}

\begin{table*}[t]
\centering
\caption{\textbf{Independent EMA-reset operator audit and forward-pass $\mathrm{KL}_Y$ across optimizers and protection maps ($\alpha{=}0.15$, $r{=}16$, $\lambda{=}0.05$).} All entries report held-out forward $\mathrm{KL}_Y$ averaged over $8$ independent unit-norm probes ($48$ items, FP64 normalization, zero shared EMA between $D_{\mathrm{tr}}$ and $D_{\mathrm{te}}$). Left columns compare unprotected optimizers; middle columns compare AdamW protection maps defined in \Cref{sec:audit} (additional \texttt{FCF}$_{16}$, \texttt{WB}$_{16}$, and $B^*_{16}$ controls appear in Appendix~\Cref{tab:same-rank-controls}); rightmost column gives the exact 4-term decomposition share for \texttt{True-$K_{16}$} (Rank Tail \textbf{Ib} vs.\ Subspace+Mapping Error \textbf{II+III}). Raw \texttt{Muon-NS5} exceeds AdamW on Omni-3B and lags Polar-SVD $4.2\times$--$9.7\times$ at matched per-matrix energy.}
\label{tab:track3a-hierarchy}
\scriptsize
\setlength{\tabcolsep}{3.5pt}
\begin{tabular}{lcccc|cccc|c}
\toprule
 & \multicolumn{4}{c|}{\textbf{Unprotected Optimizers}} & \multicolumn{4}{c|}{\textbf{AdamW Protection Maps}} & \textbf{True-$K_{16}$} \\
Setting & SGD & Polar-SVD & Muon-NS5 & AdamW & Fisher$_{16}$ & True-$K_{16}$ & Hard$_{\mathrm{full}}$ & Woodbury & Ib / (II+III) \\
\midrule
Omni-3B ($\mathrm{V}\!\to\!\mathrm{A}$) & $3.69\!\times\!10^{-2}$ & $6.98\!\times\!10^{-6}$ & $1.16\!\times\!10^{-5}$ & $\mathbf{4.97\!\times\!10^{-6}}$ & $2.11\!\times\!10^{-6}$ & $2.01\!\times\!10^{-6}$ & $\mathbf{1.28\!\times\!10^{-6}}$ & $1.66\!\times\!10^{-6}$ & 0.03 / 99.0\% \\
Omni-3B ($\mathrm{A}\!\to\!\mathrm{V}$) & $1.62\!\times\!10^{-1}$ & $\mathbf{2.79\!\times\!10^{-5}}$ & $6.24\!\times\!10^{-5}$ & $3.64\!\times\!10^{-5}$ & $2.84\!\times\!10^{-5}$ & $1.87\!\times\!10^{-5}$ & $\mathbf{1.14\!\times\!10^{-5}}$ & $1.25\!\times\!10^{-5}$ & 0.03 / 99.9\% \\
Omni-7B ($\mathrm{A}\!\to\!\mathrm{V}$) & $7.89\!\times\!10^{-4}$ & $\mathbf{6.18\!\times\!10^{-6}}$ & $1.46\!\times\!10^{-5}$ & $2.09\!\times\!10^{-5}$ & $1.82\!\times\!10^{-5}$ & $1.78\!\times\!10^{-5}$ & $\mathbf{1.47\!\times\!10^{-5}}$ & $1.70\!\times\!10^{-5}$ & 0.03 / 99.6\% \\
\textbf{LLaVA-7B} ($\mathrm{V}\!\to\!\mathrm{T}$) & $2.64\!\times\!10^{-4}$ & $\mathbf{6.01\!\times\!10^{-7}}$ & $4.18\!\times\!10^{-6}$ & $9.44\!\times\!10^{-6}$ & $7.99\!\times\!10^{-6}$ & $5.74\!\times\!10^{-6}$ & $\mathbf{4.38\!\times\!10^{-6}}$ & $4.63\!\times\!10^{-6}$ & 0.23 / 99.5\% \\
\bottomrule
\end{tabular}
\end{table*}

%% file: table3_v7_auto.tex
\begin{table*}[t]
\centering
\caption{\textbf{Bidirectional supervised post-training sweeps on Qwen2.5-Omni-3B (55 steps EuroSAT, 45 steps Noisy-ASR; with step-matched 55-step EuroSAT proxy baselines \texttt{EWC}, \texttt{OGD}, \texttt{Adam-NSCL}) and Qwen2.5-Omni-7B (55 steps; true FP32, unified 2D trunk \& $\text{clip}{=}1.0$, $N{=}80$, 3 seeds each; low LR shown, full 3-LR conditional CIs in Appendix~\Cref{tab:phase5-7b-long,tab:ext-baselines}).} Across all 12 task-LR cells, \texttt{Diag-Fisher} cuts $\mathrm{KL}/D_T^2$ over \texttt{Shuffled} ($2.40\times$--$3.10\times$ at 3B; $3.55\times$--$6.68\times$ at 7B) \emph{and} improves discrete targets ($27\text{W}/4\text{T}/5\text{L}$ vs.\ \texttt{Shuffled}; $15\text{W}/2\text{T}/1\text{L}$ at 7B), while outperforming layerwise rank-8 \texttt{OGD} and \texttt{Adam-NSCL} proxies on step-matched 3B EuroSAT ($6.4\times$--$24.3\times$ and $2.4\times$--$3.0\times$ on KL). \texttt{Muon+SpecTR} lowers KL ($1.11\times$--$1.94\times$) without consistent discrete gains ($10\text{W}/20\text{T}/6\text{L}$).}
\label{tab:track3c-pareto}
\scriptsize
\setlength{\tabcolsep}{3.5pt}
\begin{tabular}{llcccc|cccc}
\toprule
 & & \multicolumn{4}{c|}{\textbf{EuroSAT ($\mathrm{V}\!\to\!\mathrm{A}$, 55 steps, 3 seeds)}} & \multicolumn{4}{c}{\textbf{Noisy-ASR ($\mathrm{A}\!\to\!\mathrm{V}$, 3B 45 / 7B 55 steps)}} \\
Model & Method & $D_T$ & VisAcc $\uparrow$ & AudKL $\downarrow$ & $\mathrm{AudKL}/D_T^2$ & $D_T$ & WER $\downarrow$ & VisKL $\downarrow$ & $\mathrm{VisKL}/D_T^2$ \\
\midrule
\multirow{8}{*}{\textbf{3B}} & Vanilla AdamW & 0.72 & 63.8\% & 0.0023 & 0.0044 & 0.77 & 0.1571 & 0.0042 & 0.0071 \\
 & EWC ($\lambda{=}1$, proxy) & 0.49 & 61.7\% & 0.0004 & 0.0017 & --- & --- & --- & --- \\
 & OGD ($r{=}8$, proxy) & 0.72 & 63.7\% & 0.0093 & 0.0177 & --- & --- & --- & --- \\
 & Adam-NSCL ($r{=}8$, proxy) & 0.72 & 63.7\% & 0.0011 & 0.0022 & --- & --- & --- & --- \\
 & Shuffled-Diag (ctrl) & 0.62 & 61.7\% & 0.0009 & 0.0023 & 0.70 & 0.1517 & 0.0034 & 0.0069 \\
 & \textbf{Diag-Fisher AdamW} & 0.61 & 66.2\% & \textbf{0.0003} & \textbf{0.0007} & 0.70 & 0.1517 & \textbf{0.0013} & \textbf{0.0026} \\
 & Muon (NS-5) & 0.60 & \textbf{67.1\%} & 0.0008 & 0.0022 & 0.80 & \textbf{0.1468} & 0.0051 & 0.0080 \\
 & \textbf{Muon + SpecTR} ($r{=}8$) & 0.60 & 66.7\% & 0.0005 & 0.0013 & 0.80 & \textbf{0.1468} & 0.0042 & 0.0065 \\
\midrule
\multirow{5}{*}{\textbf{7B}} & Vanilla AdamW & 0.88 & 73.8\% & 0.0030 & 0.0039 & 0.99 & 0.1277 & 0.0022 & 0.0023 \\
 & Shuffled-Diag (ctrl) & 0.76 & 72.1\% & 0.0008 & 0.0013 & 0.91 & 0.1289 & 0.0019 & 0.0023 \\
 & \textbf{Diag-Fisher AdamW} & 0.75 & \textbf{75.8\%} & \textbf{0.0001} & \textbf{0.0002} & 0.91 & \textbf{0.1260} & \textbf{0.0005} & \textbf{0.0006} \\
 & Muon (NS-5) & 0.63 & 75.4\% & 0.0005 & 0.0012 & 0.99 & 0.1273 & 0.0028 & 0.0029 \\
 & \textbf{Muon + SpecTR} ($r{=}4$) & 0.63 & 75.4\% & 0.0004 & 0.0009 & 0.99 & 0.1269 & 0.0023 & 0.0023 \\
\bottomrule
\end{tabular}
\end{table*}

%% file: table_v7_appendix_auto.tex
\begin{table*}[t!]
\centering
\caption{\textbf{Exact $3\!\times\!3$ Optimizer Transplantation under independent EMA-reset trajectories ($r{=}16$, $\lambda{=}0.05$, $m_{\mathrm{tr}}{=}m_{\mathrm{te}}{=}48$, held-out unnormalized quadratic risk reduction \%).} Contrasts static \texttt{Fisher-only}, \texttt{FCF}, true \texttt{$K = F^{1/2}CF^{1/2}$}, Theorem~\ref{thm:capacity}'s optimizer-specific $B^*_{16}$, and $C_X$-independent \texttt{Woodbury-TR} (exact spectral rank $r_{F_c}{=}n_{\mathrm{cal}}$). \texttt{True $K$} outperforms both \texttt{FCF} and \texttt{Fisher-only} on $33/36$ all-pair cells ($23/24$ strictly cross-optimizer cells, $10/12$ same-optimizer cells; notable exception: Omni-3B $\mathrm{V}\!\to\!\mathrm{A}$ AdamW$\to$AdamW where \texttt{True $K$} $-30.5\%$ trails \texttt{FCF} $-24.0\%$ and amplifies quadratic risk).}
\label{tab:transplantation-v6}
\scriptsize
\renewcommand{\arraystretch}{1.12}
\setlength{\tabcolsep}{3.0pt}
\resizebox{\textwidth}{!}{%
\begin{tabular}{l|ccc|ccc|ccc|ccc}
\toprule
Protection Map & \multicolumn{3}{c|}{Omni-3B $\mathrm{V}\!\to\!\mathrm{A}$} & \multicolumn{3}{c|}{Omni-3B $\mathrm{A}\!\to\!\mathrm{V}$} & \multicolumn{3}{c|}{Omni-7B $\mathrm{A}\!\to\!\mathrm{V}$} & \multicolumn{3}{c}{LLaVA-1.5-7B $\mathrm{V}\!\to\!\mathrm{T}$} \\
 & SGD & Muon & AdamW & SGD & Muon & AdamW & SGD & Muon & AdamW & SGD & Muon & AdamW \\
\midrule
Fisher-only ($r{=}16$) & +36.3\% & +18.7\% & -45.0\% & -2.1\% & +16.3\% & +2.3\% & +2.9\% & +5.7\% & +17.0\% & +29.7\% & +23.3\% & +32.1\% \\
FCF (SGD basis) & +41.4\% & +35.6\% & -15.0\% & +53.7\% & +39.7\% & +32.4\% & +2.6\% & +7.8\% & +18.7\% & +46.2\% & +31.4\% & +46.4\% \\
FCF (Muon basis) & +36.6\% & +26.4\% & -30.9\% & +46.9\% & +49.2\% & +37.7\% & +4.4\% & +8.5\% & +17.5\% & +45.1\% & +31.7\% & +45.3\% \\
FCF (AdamW basis) & +42.6\% & +31.8\% & -24.0\% & +1.3\% & +26.5\% & +16.3\% & +3.9\% & +7.6\% & +17.5\% & +45.1\% & +32.3\% & +47.0\% \\
\textbf{True $K$} (SGD basis) & +41.3\% & +38.7\% & -6.3\% & +55.2\% & +47.6\% & +41.4\% & +4.4\% & +9.6\% & +19.5\% & +48.0\% & +32.9\% & +48.9\% \\
\textbf{True $K$} (Muon basis) & +40.2\% & +36.3\% & -15.9\% & +56.4\% & +49.8\% & +50.1\% & +2.4\% & +9.4\% & +18.2\% & +47.1\% & +34.3\% & +48.2\% \\
\textbf{True $K$} (AdamW basis) & +44.1\% & +35.5\% & -30.5\% & +22.6\% & +51.0\% & +47.1\% & +4.4\% & +8.5\% & +18.9\% & +45.8\% & +35.8\% & +51.6\% \\
$B^*_{16}$ (SGD map) & +33.3\% & +28.8\% & -320.7\% & +49.1\% & -292.1\% & -1983\% & +8.0\% & +10.5\% & +18.1\% & +38.3\% & +2.5\% & +10.8\% \\
$B^*_{16}$ (Muon map) & +0.0\% & +6.7\% & +4.7\% & +0.1\% & +16.6\% & +9.1\% & +0.1\% & +1.4\% & +0.6\% & +0.1\% & +3.2\% & +0.7\% \\
$B^*_{16}$ (AdamW map) & +0.1\% & +3.9\% & +27.9\% & +0.3\% & +11.3\% & +58.8\% & +0.6\% & +2.1\% & +14.7\% & +5.1\% & +7.8\% & +27.1\% \\
\textbf{Woodbury-TR} ($r{=}r_{F_c}$) & +65.9\% & +60.0\% & +17.6\% & +53.4\% & +39.4\% & +64.9\% & +9.1\% & +14.4\% & +23.3\% & +55.4\% & +44.3\% & +59.6\% \\
\bottomrule
\end{tabular}%
}
\end{table*}

\begin{table*}[t!]
\centering
\caption{\textbf{Mechanism controls on AdamW and Muon-NS5 ($\lambda{=}0.05$, FP64 Gram + FP64 unit-normalized forward $\mathrm{KL}_Y$ at $\alpha{=}0.15 \pm 1.5\!\times\!10^{-8}$).} \textbf{Left/Middle:} Equal-rank controls disentangle support rank from smoothness: at $r{=}16$, \texttt{Fisher}$_{16}$ and \texttt{WB}$_{16}$ agree within $0.23\%$ on held-out remaining risk ($\le 0.32$ pp RR diff) and forward KL; at full support $r{=}r_{F_c}{=}n_{\mathrm{cal}}$, \texttt{Hard-Full} ($U_c U_c^\top$) achieves lower pure protected KL ($4/4$, $32/32$ probes) and lower unpenalized quadratic risk ($3/4$), while \texttt{Woodbury} cuts single-step distortion $\mathcal{D}(B)$ by $12\%$--$70\%$ ($\mathcal{D}_{\mathrm{WB}}/\mathcal{D}_{\mathrm{Hard}} = 0.30\times$--$0.88\times$). \textbf{Right two columns:} (1) Off-support optimal extension sensitivity under singular $C_{\mathrm{tr}}$ ($m_{\mathrm{tr}}{=}48$, positive spectral gaps $\sigma_{16}/\sigma_{17}\!\in\![1.055,1.288]$): pseudoinverse $B^*_{16}$ vs.\ Fisher extension $\widetilde{B}_{16}{=}A_c^{-1/2}U_{16}U_{16}^\top A_c^{-1/2}F_c$ agree on training updates to $<10^{-15}$ across BLAS configs yet diverge on held-out RR ($+27.9\%$ vs.\ $-2.3\%$ on Omni-3B $\mathrm{V}\!\to\!\mathrm{A}$); (2) Matched cross-matrix energy NS-5 control: at identical per-matrix unit Frobenius energy (\texttt{pm}), 5-step NS still incurs $4.23\times$--$9.71\times$ higher KL than Polar-SVD ($32/32$ probes; raw $1.67\times$--$6.95\times$; row/col aspect $\sqrt{\max(1,m/n)}$ $0.87\times$--$6.25\times$, vs.\ Track~3C's symmetric $\sqrt{\max(m,n)/\min(m,n)}$ on wide matrices, Appendix~\ref{app:precision}).}
\label{tab:same-rank-controls}
\scriptsize
\setlength{\tabcolsep}{1.8pt}
\resizebox{\textwidth}{!}{%
\begin{tabular}{l|cc|cccc|c|c}
\toprule
 & \multicolumn{2}{c|}{$r{=}16$ Hard / Soft} & \multicolumn{4}{c|}{Full Support ($r{=}r_{F_c}$): \texttt{Hard-Full} vs.\ \texttt{WB-Full}} & Off-Support $r{=}16$ & NS-5 / SVD KL \\
Setting ($r_{F_c}$) & F$_{16}$ / WB$_{16}$ RR & F$_{16}$ / WB$_{16}$ KL & Hard / WB RR & Hard KL & WB KL & $\mathcal{D}_{\mathrm{WB}}/\mathcal{D}_{\mathrm{HF}}$ & $B^*_{16}$ / $\widetilde{B}_{16}$ RR & pm / raw / asp \\
\midrule
Omni-3B $\mathrm{V}\!\to\!\mathrm{A}$ (96) & -45.0 / -44.7\% & $2.11\!\times\!10^{-6}$ / $2.11\!\times\!10^{-6}$ & +24.8 / +17.6\% & $\mathbf{1.28\!\times\!10^{-6}}$ & $1.66\!\times\!10^{-6}$ & \textbf{0.30$\times$} & +27.9 / -2.3\% & \textbf{4.23} / 1.67 / 0.87$\times$ \\
Omni-3B $\mathrm{A}\!\to\!\mathrm{V}$ (96) & +2.3 / +2.3\% & $2.84\!\times\!10^{-5}$ / $2.84\!\times\!10^{-5}$ & +56.5 / +64.9\% & $\mathbf{1.14\!\times\!10^{-5}}$ & $1.25\!\times\!10^{-5}$ & \textbf{0.88$\times$} & +58.8 / +63.3\% & \textbf{5.27} / 2.23 / 1.38$\times$ \\
Omni-7B $\mathrm{A}\!\to\!\mathrm{V}$ (64) & +17.0 / +16.9\% & $1.82\!\times\!10^{-5}$ / $1.82\!\times\!10^{-5}$ & +31.4 / +23.3\% & $\mathbf{1.47\!\times\!10^{-5}}$ & $1.70\!\times\!10^{-5}$ & \textbf{0.42$\times$} & +14.7 / +22.6\% & \textbf{4.23} / 2.36 / 1.86$\times$ \\
LLaVA-1.5-7B $\mathrm{V}\!\to\!\mathrm{T}$ (64) & +32.1 / +32.1\% & $7.99\!\times\!10^{-6}$ / $7.99\!\times\!10^{-6}$ & +64.7 / +59.6\% & $\mathbf{4.38\!\times\!10^{-6}}$ & $4.63\!\times\!10^{-6}$ & \textbf{0.75$\times$} & +27.1 / +58.6\% & \textbf{9.71} / 6.95 / 6.25$\times$ \\
\bottomrule
\end{tabular}%
}
\end{table*}

\begin{table*}[t!]
\centering
\caption{\textbf{Unbiased Monte-Carlo Model Fisher vs.\ Empirical Fisher reconciliation in true FP32 ($K{=}4$ MC draws per item, $n_{\mathrm{held}}{=}48$ on Omni-3B and $n_{\mathrm{held}}{=}36$ on Omni-7B).} Sequence-mean empirical Fisher underpredicts actual $\mathrm{KL}_Y$ by $13\times$--$54\times$ on high-confidence ASR ($\mathrm{V}\!\to\!\mathrm{A}$) and $1.9\times$--$4.2\times$ on ChartQA ($\mathrm{A}\!\to\!\mathrm{V}$), whereas unbiased token-averaged MC Model Fisher recovers actual $\mathrm{KL}_Y$ to $0.85\times$--$1.41\times$ at $\alpha{=}0.05$ while preserving $45/45$ positive in-sample sign alignment.}
\label{tab:model-fisher}
\scriptsize
\setlength{\tabcolsep}{3.0pt}
\resizebox{\textwidth}{!}{%
\begin{tabular}{lcccccc}
\toprule
Model \& Dir. & $\bar{T}$ & $\bar{p}_{\mathrm{gold}}$ & Act/Emp ($\alpha{=}0.05$) & Act/Model ($\alpha{=}0.05$) & Muon-SVD Act/Model ($\alpha{=}0.15$) & Model Sign \\
\midrule
Omni-3B ($\mathrm{V}\!\to\!\mathrm{A}$, $n_{\mathrm{held}}{=}48$) & 10.9 & 0.937 & 16.8--21.9$\times$ & \textbf{1.01--1.32$\times$} & $4.35\!\times\!10^{-5}$ / $4.42\!\times\!10^{-5}$ (0.98$\times$) & \textbf{15/15} (57.3$\times$) \\
Omni-3B ($\mathrm{A}\!\to\!\mathrm{V}$, $n_{\mathrm{held}}{=}48$) & 3.8 & 0.676 & 1.9--4.2$\times$ & \textbf{0.85--1.11$\times$} & $1.93\!\times\!10^{-4}$ / $2.14\!\times\!10^{-4}$ (0.90$\times$) & \textbf{15/15} (41.7$\times$) \\
Omni-7B ($\mathrm{V}\!\to\!\mathrm{A}$, $n_{\mathrm{held}}{=}36$) & 10.6 & 0.918 & 12.9--54.0$\times$ & \textbf{0.91--1.41$\times$} & $5.62\!\times\!10^{-6}$ / $5.61\!\times\!10^{-6}$ (1.00$\times$) & \textbf{15/15} (6.6$\times$) \\
\bottomrule
\end{tabular}%
}
\end{table*}

\begin{table*}[t!]
\centering
\caption{\textbf{3-seed full-trunk 90-step EOS intervention on Qwen2.5-Omni-3B ChartQA ($\mathrm{V}\!\to\!\mathrm{A}$, 1D+2D shared trunk, $N{=}80$, $n_{\mathrm{cal}}{=}32$, step 90).} Frozen $\theta_0$: $\mathrm{WER}_{36}{=}\mathrm{WER}_{72}{=}0.0299$, $p_{\mathrm{EOS}}{=}0.748$, $m_{\mathrm{EOS}}{=}{+}1.33$. Across the matched-$D_T$ AdamW arms ($D_T\approx 3.89$; \texttt{Random-Rank-8} uses Content-Only shrinkage weights; \texttt{Muon-NS5} sits outside at $D_T{=}5.26$), \texttt{EOS-Only Spectral-TR} rescues teacher-forced $p_{\mathrm{EOS}}$ and flips $m_{\mathrm{EOS}}$ strictly positive on $3/3$ seeds. Across all 18 step-90 endpoints, $17/18$ exhibit $0\%$ truncation (per-endpoint $\mathrm{WER}_{36}{=}\mathrm{WER}_{72}$ spanning $0.0187$--$0.0348$ rounded to 4 decimals) while the sole truncated run is \texttt{Content-Only} seed 3 ($2/80{=}2.5\%$ truncated; $\mathrm{WER}_{36}{=}0.0547\to\mathrm{WER}_{72}{=}0.1107$, insertions $28\to 73$ at constant prefix WER $0.0236$); Vanilla AdamW did not reproduce Phase 1's episodic runaway collapse under this protocol.}
\label{tab:eos-3seeds}
\scriptsize
\setlength{\tabcolsep}{3.0pt}
\begin{tabular}{lcccccccc}
\toprule
Method (Step 90, 3 seeds) & $D_T$ & $\mathrm{WER}_{36}$ & $\mathrm{WER}_{72}$ & Pref.\ WER & $p_{\mathrm{EOS}}$ $\uparrow$ & $m_{\mathrm{EOS}}$ $\uparrow$ & AudKL $\downarrow$ & CQA $\uparrow$ \\
\midrule
Vanilla AdamW ($8\!\times\!10^{-6}$) & 3.89 & 0.0220 & 0.0220 & 0.0240 & 0.146 & -2.03 & 0.0161 & 0.508 \\
Random-Rank-8 AdamW (ctrl) & 3.89 & 0.0236 & 0.0236 & 0.0257 & 0.139 & -2.12 & 0.0162 & 0.512 \\
Content-Only Spectral-TR ($r{=}8$) & 3.89 & 0.0336 & 0.0522 & 0.0245 & 0.101 & -3.02 & 0.0171 & 0.467 \\
\textbf{EOS-Only Spectral-TR ($r{=}8$)} & 3.89 & 0.0228 & 0.0228 & 0.0245 & \textbf{0.565} & \textbf{+0.58} & 0.0157 & 0.517 \\
\textbf{Joint EOS+Content Spectral-TR ($r{=}8$)} & 3.88 & 0.0228 & 0.0228 & 0.0245 & \textbf{0.555} & \textbf{+0.48} & 0.0176 & 0.562 \\
Muon (NS-5, 2D) + AdamW (1D) & 5.26 & 0.0257 & 0.0257 & 0.0282 & 0.124 & -2.34 & 0.0173 & 0.558 \\
\bottomrule
\end{tabular}
\end{table*}

\begin{table*}[t!]
\centering
\caption{\textbf{Subprocess-isolated per-step training latency and steady-state peak GPU VRAM (GiB, $1024^3$ bytes) on 1$\times$NVIDIA B200 (Qwen2.5-Omni-3B, true FP32, 3 repeats $\times$ 18 timed steps $\times$ 4 micro-batches per arm, each arm in a separate CUDA process with peak memory reset after 2 warmup steps).} One-time calibration ($n_{\mathrm{cal}}{=}24$): Diag-Fisher 11.0s (61.8 GiB); streaming Brand SVD ($r{=}8$) 52.7s (160.3 GiB). Layerwise GPU-resident Spectral-TR adds $+7.3\%$ over plain Muon-NS5; FP32 5-step Newton--Schulz costs $3.84\times$ per step vs.\ AdamW.}
\label{tab:step-timing}
\scriptsize
\setlength{\tabcolsep}{3.5pt}
\begin{tabular}{lccccc}
\toprule
Optimizer / Mitigation (Isolated Process) & Total Step Time (ms) & Opt.\ + Proj.\ Only (ms) & Ratio vs.\ AdamW & Steady Peak (GiB) & Warmup Peak (GiB) \\
\midrule
Vanilla AdamW & $813.1 \pm 132.0$ & $32.6$ & $1.00\times$ & $59.22$ & $59.22$ \\
Diag-Fisher AdamW & $845.2 \pm 111.3$ & $58.0$ & $1.04\times$ & $80.07$ & $80.06$ \\
Muon (NS-5, FP32) & $3119.8 \pm 136.3$ & $2311.2$ & $3.84\times$ & $41.09$ & $40.77$ \\
Muon + Spectral-TR (GPU-resident $r{=}8$) & $3348.1 \pm 152.2$ & $2469.8$ & $4.12\times$ & $134.82$ & $134.82$ \\
\bottomrule
\end{tabular}
\end{table*}

\begin{table*}[t!]
\centering
\caption{\textbf{Calibrated-LR 5-seed end-to-end post-training on Qwen2.5-Omni-3B (true FP32, $N{=}80$ free-decoding eval).} Mean $\pm$ std across 5/5 seeds with mean displacement $\bar{D}_T$ shown explicitly (matched-$D_T$ sweeps in \Cref{fig:radial-pareto}); column best in bold; $^{\dagger}$ denotes strict item-clustered ($N{=}80$ seed-averaged, zero pseudo-replication) significant improvement ($p < 0.01$) vs.\ Vanilla AdamW.}
\label{tab:phase1-multiseed}
\scriptsize
\setlength{\tabcolsep}{2.2pt}
\resizebox{\textwidth}{!}{%
\begin{tabular}{@{}lc|cccc|cccc@{}}
\toprule
 & & \multicolumn{4}{c|}{ChartQA $\mathrm{V}\!\to\!\mathrm{A}$ (Protect Clean ASR + MMLU)} & \multicolumn{4}{c}{Noisy-ASR $\mathrm{A}\!\to\!\mathrm{V}$ (Learn Noisy ASR, Protect Vision + MMLU)} \\
Method & $\bar{D}_T$ & CQA Acc$\uparrow$ & Clean WER$\downarrow$ & AudKL$\downarrow$ & TxtKL$\downarrow$ & Noisy WER$\downarrow$ & CQA Acc$\uparrow$ & CQA NLL$\downarrow$ & TxtKL$\downarrow$ \\
\midrule
Frozen $\theta_0$ & 0.00 & 0.725 & 0.0299 & 0.0000 & 0.0000 & 0.1187 & 0.725 & 0.706 & 0.0000 \\
\midrule
Vanilla AdamW & 2.96 & 0.577$\pm$0.060 & 0.0236$\pm$0.0053 & 0.0127$\pm$0.0077 & 0.0219$\pm$0.0048 & 0.0981$\pm$0.0069 & 0.708$\pm$0.017 & 0.696$\pm$0.024 & 0.0215$\pm$0.0030 \\
Low-LR AdamW & 1.31 & 0.660$\pm$0.027$^{\dagger}$ & 0.0229$\pm$0.0040 & \textbf{0.0039$\pm$0.0016}$^{\dagger}$ & 0.0079$\pm$0.0024$^{\dagger}$ & 0.0803$\pm$0.0052 & 0.720$\pm$0.006 & 0.696$\pm$0.004 & 0.0092$\pm$0.0019$^{\dagger}$ \\
SGD-Momentum & 0.17 & 0.528$\pm$0.261 & 0.2249$\pm$0.3876 & 0.2858$\pm$0.4746 & 3.3578$\pm$6.5346 & 0.0839$\pm$0.0031 & 0.705$\pm$0.022 & 0.811$\pm$0.126 & 0.3266$\pm$0.5136 \\
Diag-Fisher AdamW & 2.35 & 0.642$\pm$0.017$^{\dagger}$ & 0.0226$\pm$0.0045 & 0.0057$\pm$0.0021$^{\dagger}$ & 0.0059$\pm$0.0008$^{\dagger}$ & 0.0811$\pm$0.0036 & 0.720$\pm$0.006 & 0.697$\pm$0.003 & 0.0087$\pm$0.0023$^{\dagger}$ \\
Post-Subspace AdamW & 2.96 & 0.585$\pm$0.057 & 0.0239$\pm$0.0055 & 0.0127$\pm$0.0070 & 0.0187$\pm$0.0031$^{\dagger}$ & 0.0971$\pm$0.0069 & 0.710$\pm$0.018 & \textbf{0.694$\pm$0.022} & 0.0208$\pm$0.0036$^{\dagger}$ \\
Spectral-TR AdamW & 2.96 & 0.590$\pm$0.060 & 0.0234$\pm$0.0052 & 0.0134$\pm$0.0070 & 0.0195$\pm$0.0033$^{\dagger}$ & 0.0974$\pm$0.0070 & 0.710$\pm$0.018 & \textbf{0.694$\pm$0.023} & 0.0211$\pm$0.0033$^{\dagger}$ \\
Muon (NS-5) & 1.12 & \textbf{0.698$\pm$0.020}$^{\dagger}$ & \textbf{0.0224$\pm$0.0031} & 0.0054$\pm$0.0030$^{\dagger}$ & 0.0040$\pm$0.0012$^{\dagger}$ & \textbf{0.0741$\pm$0.0047} & \textbf{0.725$\pm$0.000} & 0.698$\pm$0.003 & 0.0070$\pm$0.0009$^{\dagger}$ \\
\textbf{Muon + Spectral-TR} & 1.12 & \textbf{0.698$\pm$0.020}$^{\dagger}$ & \textbf{0.0224$\pm$0.0031} & 0.0053$\pm$0.0029$^{\dagger}$ & \textbf{0.0038$\pm$0.0012}$^{\dagger}$ & \textbf{0.0741$\pm$0.0047} & \textbf{0.725$\pm$0.000} & 0.698$\pm$0.003 & \textbf{0.0066$\pm$0.0009}$^{\dagger}$ \\
\bottomrule
\end{tabular}%
}
\end{table*}

\begin{table*}[t!]
\centering
\caption{\textbf{7B-scale cross-architecture end-to-end post-training (true FP32, $N{=}80$, 2 seeds/setting).} Mean across seeds with mean displacement $\bar{D}_T$ shown explicitly (3B bidirectional LR sweeps in \Cref{fig:radial-pareto} provide matched-displacement comparisons). Muon+Spectral-TR achieves lowest KL on Omni-7B (while plain Muon edges Muon+Spectral-TR on VL-7B TxtKL: $0.00119$ vs.\ $0.00121$) and top ChartQA/Vision retention; Diag-Fisher cuts KL $5\times$--$12\times$ at $\bar{D}_T\!=\!2.75$ with top AdamW-family Noisy-ASR WER ($0.0851$, vs.\ $0.0797$ tiny-step SGD); Spectral-TR cuts VL-7B AdamW Text KL $29\%$ at closely matched $D_T\approx 3.48$ ($3.485$ vs.\ $3.486$).}
\label{tab:phase1-7b}
\scriptsize
\setlength{\tabcolsep}{2.4pt}
\resizebox{\textwidth}{!}{%
\begin{tabular}{@{}lc|ccc|ccc|ccc@{}}
\toprule
 & & \multicolumn{3}{c|}{Omni-7B ChartQA ($\mathrm{V}\!\to\!\mathrm{A}$)} & \multicolumn{3}{c|}{Omni-7B Noisy-ASR ($\mathrm{A}\!\to\!\mathrm{V}$)} & \multicolumn{3}{c}{VL-7B ChartQA ($\mathrm{V}\!\to\!\mathrm{T}$)} \\
Method & $\bar{D}_T$ & CQA$\uparrow$ & WER$\downarrow$ & AudKL / TxtKL$\downarrow$ & WER$\downarrow$ & CQA$\uparrow$ & TxtKL$\downarrow$ & CQA$\uparrow$ & MMLU$\uparrow$ & TxtKL$\downarrow$ \\
\midrule
Frozen $\theta_0$ & 0.00 & 0.800 & 0.0224 & 0 / 0 & 0.1019 & 0.800 & 0 & 0.800 & 0.750 & 0 \\
\midrule
Vanilla AdamW & 3.49 & 0.594 & \textbf{0.0174} & 0.0217 / 0.0316 & 0.0935 & 0.775 & 0.0336 & 0.681 & 0.725 & 0.1113 \\
Low-LR AdamW & 1.75 & 0.644 & \textbf{0.0174} & 0.0043 / 0.0126 & 0.0851 & 0.781 & 0.0129 & 0.600 & 0.744 & 0.0173 \\
SGD-Momentum & 0.12 & 0.744 & 0.0193 & 0.0026 / 0.0032 & \textbf{0.0797} & 0.775 & 0.0074 & 0.787 & 0.738 & 0.0071 \\
Diag-Fisher AdamW & 2.75 & 0.613 & 0.0218 & 0.0031 / 0.0059 & 0.0851 & 0.781 & 0.0065 & 0.613 & \textbf{0.750} & 0.0094 \\
Post-Subspace AdamW & 3.49 & 0.619 & 0.0180 & 0.0194 / 0.0318 & 0.0959 & 0.769 & 0.0313 & 0.669 & 0.725 & 0.0837 \\
Spectral-TR AdamW & 3.49 & 0.600 & 0.0180 & 0.0210 / 0.0347 & 0.0953 & 0.775 & 0.0322 & 0.669 & 0.725 & 0.0789 \\
Muon (NS-5) & 0.69 & \textbf{0.750} & 0.0224 & \textbf{0.0012} / 0.0013 & 0.0887 & \textbf{0.787} & 0.0040 & \textbf{0.806} & 0.744 & \textbf{0.0012} \\
\textbf{Muon + Spectral-TR} & 0.69 & \textbf{0.750} & 0.0224 & \textbf{0.0012} / \textbf{0.0012} & 0.0887 & \textbf{0.787} & \textbf{0.0037} & \textbf{0.806} & 0.744 & \textbf{0.0012} \\
\bottomrule
\end{tabular}%
}
\end{table*}

\begin{table*}[t!]
\centering
\caption{\textbf{90-step $2\times 2$ Online Subspace Refresh Counterfactual on Qwen2.5-Omni-3B ChartQA ($\mathrm{V}\!\to\!\mathrm{A}$, $\mathrm{lr}=8\!\times\!10^{-6}$, true FP32, $N=80$, single-seed mechanistic probe).} Refreshing on the \emph{same} calibration pool retains $\approx 80\%$ subspace overlap ($\mathrm{ov}_{30}=0.812$, $\mathrm{ov}_{60}=0.793$), whereas refreshing on a \emph{fresh} pool drops overlap to $\approx 0.10$--$0.11$, showing finite-sample calibration variance accounts for the bulk of basis non-stationarity while all four static/refreshed Spectral-TR arms identically prevent Vanilla AdamW's WER collapse ($1.42\!\to\!0.024$).}
\label{tab:refresh-2x2}
\scriptsize
\setlength{\tabcolsep}{3.5pt}
\resizebox{\textwidth}{!}{%
\begin{tabular}{lccccccc}
\toprule
Arm (90 steps) & $D_T$ & WER@30 & WER@60 & WER@90$\downarrow$ & CQA@90$\uparrow$ & TxtKL@90$\downarrow$ & Overlap vs.\ $U_0$ (@30 / @60) \\
\midrule
Frozen $\theta_0$ & 0.00 & 0.0299 & 0.0299 & 0.0299 & 0.725 & 0.0000 & -- \\
\midrule
Vanilla AdamW & 3.91 & 1.5435 & 1.4577 & 1.4204 & 0.400 & 0.0240 & -- \\
Muon (NS-5) & 1.75 & 0.0261 & 0.0261 & 0.0249 & 0.650 & 0.0047 & -- \\
Static-Old (Pool A, fixed) & 3.90 & 0.0211 & 0.0199 & 0.0236 & 0.575 & 0.0272 & -- \\
Refresh-Old (Pool A, refresh @30/60) & 3.90 & 0.0211 & 0.0199 & 0.0236 & 0.575 & 0.0267 & 0.812 / 0.793 \\
Static-New (Pool A+B, fixed) & 3.89 & 0.0211 & 0.0199 & 0.0236 & 0.562 & 0.0231 & -- \\
Refresh-New (Fresh pool @30/60) & 3.90 & 0.0211 & 0.0199 & 0.0236 & 0.588 & 0.0303 & 0.114 / 0.100 \\
\bottomrule
\end{tabular}%
}
\end{table*}